\documentclass[10pt,twocolumn,letterpaper]{article}
\usepackage[pagenumbers]{cvpr}
\usepackage{amsmath,amssymb,amsthm,booktabs,multirow,graphicx,microtype}
\usepackage{needspace,placeins,colortbl,tabularx,stfloats}
\definecolor{cvprblue}{rgb}{0.21,0.49,0.74}
\usepackage[pagebackref,breaklinks,colorlinks,allcolors=cvprblue]{hyperref}

\newtheorem{proposition}{Proposition}

\newcommand{\method}{CertDefect}
\title{CertDefect: Sharing Normal Images for Reliable Industrial Inspection}

\author{Jiahao Zhang$^{*}$ \quad Xinling Wen \quad Yu Chen\\[3pt]
\normalsize Zhengzhou University of Aeronautics\\[3pt]
\normalsize $^{*}$Corresponding author: \texttt{jh\_zhang@zua.edu.cn}}
\hypersetup{pdftitle={CertDefect: Sharing Normal Images for Reliable Industrial Inspection},
  pdfauthor={Jiahao Zhang, Xinling Wen, Yu Chen}}
\begin{document}
\maketitle
\raggedbottom
\begin{abstract}
A defect detector can learn a product's normal appearance from a few images. Deploying it across a factory still requires enough normal examples to set reliable alarm thresholds for every product. Dividing this collection into separate product references wastes most of the available images at each inspection and limits how many defects the system can detect. We introduce \method, which lets every product use the entire normal collection. It samples products in the proportions specified by the production schedule and ranks each new part against the shared reference. We establish a finite-sample guarantee for the number of false alarms in a shift, including the confidence needed to reuse a reference across shifts. Our analysis proves that sharing can detect more defects than any way of dividing the same images into independent product references. It also determines how many images a factory needs to collect. Evaluations across published visual detectors show large recall gains with fewer calibration images. \method\ turns the production schedule into a practical way to make existing defect detectors substantially more effective.
\end{abstract}

\section{Introduction}
Industrial defect detection has made rapid progress: a few normal images can teach a model what a product should look like~\cite{patchcore,dinov2,anomalydino,subspacead}, and one network can now inspect many products~\cite{uniad,inpformer,dinomaly}. A factory must still decide which scores should trigger an alarm. Too many false alarms slow inspection and consume operator attention. Setting reliable thresholds across many products can require more normal images than fitting the detector itself. This deployment cost grows as the factory adds products.

The usual approach builds a separate normal reference for each product and ranks each incoming score against that reference~\cite{batesoutlier,marques2025}. A small collection split across many products leaves each inspection with only a handful of comparison scores. The resulting coarse ranks can suppress even a defect that scores above every normal reference image. Improving the visual features preserves this sampling restriction. Reallocating the same images makes some references longer and others shorter. The central bottleneck is that each inspection uses only a small part of the collected data.

\begin{figure}[t]
\centering
\includegraphics[width=\linewidth]{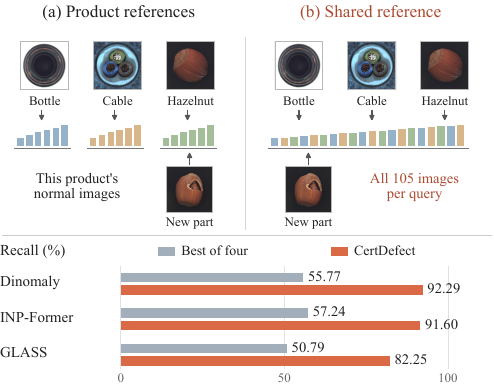}
\caption{Shared normal images improve defect detection. Top: schematic product-specific references and one shared collection. Bottom: recall on three fixed visual detectors, compared with the best of four calibration baselines. All comparisons use 105 calibration images across fifteen MVTec AD products and the same shift false-alarm requirement.}
\label{fig:core}
\end{figure}

The production schedule supplies the information needed to share the collection. We introduce \method: sample a product according to its planned inspection share, collect a normal image, and repeat until the budget is used. Every product then ranks its new images against the whole collection. The detector stays unchanged. This simple change in data collection lets every reference image support decisions across the line.

The statistical challenge is to connect this random collection to a shift containing fixed numbers of known products. A factory needs a limit on how often false alarms exceed its shift allowance. Shared calibration makes the alarms dependent~\cite{batesoutlier}. Exact batch-coverage laws describe exchangeable reference and future observations~\cite{marques2025}; batch conformal classification predicts joint label vectors~\cite{gazin2025}. Here the production plan fixes the future product counts, and each product may have its own normal-score distribution. We connect the shared reference's score gaps to this fixed-count alarm total. The result sets both the threshold and the required collection size.

Our strongest result is a separation in what the same collection budget can achieve. A shared reference can exceed the detection ceiling of every independent product-reference allocation. On the fifteen-product workload, detecting every defect above all normal scores requires at least 186 separate-reference images; 67 shared images suffice. Any shared rank rule with independent decisions needs at least 64. We also derive the exact worst-case probability of installing an unreliable reference, giving factories a direct choice between a shift-level requirement and the stronger requirement for reusing one reference across shifts.

The empirical gains are large. With 105 calibration images on MVTec AD~\cite{mvtec}, \method\ reaches 92.29\% recall with Dinomaly. The best of four primary calibration baselines reaches 55.77\%. A strong comparison using the identical shared collection isolates the additional gain from the count calculation. Across ten published detectors and two datasets~\cite{visa}, the shared design improves mean recall in all forty-eight primary settings. The experiments separately measure the cost of reliable reference reuse and show how collection size, product count and production mix affect detection.

\begin{figure}[t]
\centering
\includegraphics[width=\linewidth]{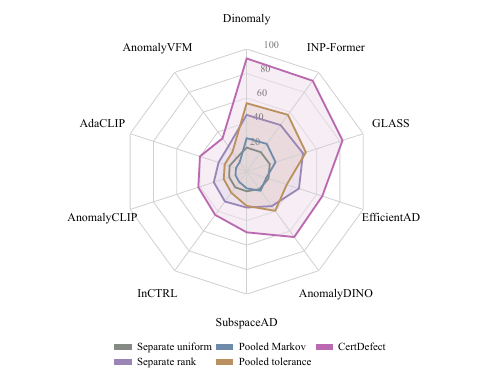}
\caption{Recall across ten visual detectors at a 105-image calibration budget. Each axis uses the same workload and shift false-alarm requirement. All five rules receive the same total normal-image cost, including independent score references.}
\label{fig:all-detectors}
\end{figure}

\section{Related Work}
\paragraph{Visual Anomaly Detection.}
Industrial benchmarks cover appearance defects, logical anomalies and acquisition changes~\cite{mvtec,visa,realiad,mpdd,loco,mvtecad2,realiadd3}. Visual features~\cite{wideresnet,dinov2} support memory and density models~\cite{padim,patchcore,differnet,cflow}, reconstruction~\cite{rd4ad,stfpm,efficientad}, and synthetic-anomaly learning~\cite{cutpaste,draem,simplenet,realnet,glass}. Recent methods improve representations~\cite{uninet,wavemamba,dcpsfr,dfm}, share models across categories~\cite{uniad,inpformer,dinomaly}, or reduce fitting examples~\cite{regad,subspacead,anomalydino,raid}. Vision--language models enable unseen-category detection~\cite{clip,winclip,anomalyclip,adaclip,aaclip,univad}; InCTRL uses a few normal references~\cite{inctrl}, and AnomalyVFM adapts foundation models for zero-shot detection~\cite{anomalyvfm}. These methods improve the visual score. Setting an alarm threshold introduces a separate normal-image requirement, central to operational evaluation~\cite{bestpractices}. \method\ shares this calibration collection across products while preserving the detector.

\paragraph{Conformal Prediction.}
Conformal methods convert reference scores into rank tests~\cite{vovk,shafer,angelopoulos,confot}. Bates et al.~\cite{batesoutlier} account for shared calibration in conditional outlier tests and uniform false-positive bounds. Marques~\cite{marques2025} derives the deterministic-rank batch-coverage law and a calibration-size criterion. Gazin et al.~\cite{gazin2025} construct batch label-prediction sets, including class-conditional coverage under label shift. The production plan in our setting specifies known products and fixed future counts. Sampling a shared reference from that plan gives each inspection access to the whole collection. Our analysis connects its rank distribution to the fixed-count alarm total and establishes the resulting advantage in collection size. Table~\ref{tab:related} compares the designs.

\paragraph{Risk Control and Sample Size.}
Risk-controlling prediction sets and conformal risk control calibrate high-probability risk and expected monotone losses~\cite{rcps,crc}. Multiple-testing methods control false discoveries among rejected hypotheses~\cite{bh,by,marandon,conformalnovelty,conformalebh,jinselect}. Adaptive inference and robust conformal methods address changes over time and contaminated references~\cite{aci,barber2023,robconformal2025}. Tolerance limits and Neyman--Pearson classification connect reference size to threshold confidence~\cite{wilks,neymanpearson}; binomial intervals estimate a fixed event probability~\cite{clopper}. \method\ uses normal rank probabilities to plan a collection for the whole production shift. Sharing also improves detection at the same collection cost.
\begin{table*}[t]
\centering\small
\setlength{\tabcolsep}{4pt}
\caption{Normal reference designs and their guarantees.}
\label{tab:related}
\begin{tabularx}{\textwidth}{@{}p{82pt}p{115pt}Xp{110pt}@{}}
\toprule
Construction & Normal reference & Guarantee & Collection design\\
\midrule
Bates et al.~\cite{batesoutlier} & Exchangeable scores & Conditional tests and false-alarm confidence & A given reference sample\\
Marques~\cite{marques2025} & Exchangeable scores & Batch coverage & Size chosen for coverage\\
Gazin et al.~\cite{gazin2025} & Class-specific references & Joint label coverage & A given labeled sample\\
Tolerance limits~\cite{wilks} & Normal scores & Confidence in a threshold & Size chosen for tail accuracy\\
\midrule
\method & Products in planned proportions & False alarms over the production shift & One collection shared by all products\\
\bottomrule
\end{tabularx}
\end{table*}

\section{Methods}\label{sec:method}
\subsection{Problem Formulation}
A shift inspects $m_c$ parts of product $c\in\{1,\ldots,C\}$, with total size $m=\sum_c m_c$. The detector is fitted independently of the calibration and future parts. Its score $s_c(x)$ increases with the evidence that image $x$ contains a defect. Let $B$ be the normal-image budget for calibration and let $D$ count normal parts incorrectly flagged during the shift. Given an allowance $q\in(0,1)$ and an allowed exceedance frequency $\delta\in(0,1)$, the inspection requirement is
\begin{equation}
 \Pr\{D>h\}\leq\delta,\qquad h=\lfloor qm\rfloor.
 \label{eq:contract}
\end{equation}
A hundred-part shift with a five-percent allowance can absorb five false alarms. Total $m$ includes defective parts; $D$ counts normal parts falsely flagged. The probability averages the collected reference and future shift. Normal calibration and future observations are independent and share each product's score distribution. The workload and score functions are fixed before collection.

\begin{figure}[t]
\centering
\includegraphics[width=\linewidth]{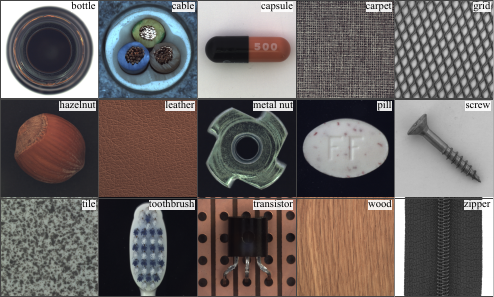}
\caption{Normal examples from all fifteen MVTec AD products. A shared reference samples these products according to their planned inspection proportions.}
\label{fig:products}
\end{figure}

\subsection{Shared Reference Calibration}
The production plan specifies product proportions $w_c=m_c/m$. To collect a reference image, draw a product with probabilities $(w_1,\ldots,w_C)$ and then sample a normal image of that product. Let $N$ be the reference size and let $F_c$ be product $c$'s normal-score distribution. The reference scores $\mathcal C=(S_1,\ldots,S_N)$ are independent draws from
\begin{equation}
 F_{\rm mix}(s)=\sum_{c=1}^Cw_cF_c(s).
 \label{eq:mixture}
\end{equation}
Its product counts are random, while the future shift keeps its planned counts $m_c$. Every new score is compared with the complete reference. Let $J(s)$ count reference scores above an incoming score $s$. At decision level $\pi\in[0,1]$, flag the part when
\begin{equation}
 \frac{J(s)+V}{N+1}\leq\pi,\qquad V\sim\mathrm{Unif}(0,1).
 \label{eq:gate}
\end{equation}
Each part uses an independent draw $V$. Ties receive independent uniform marks before ranking. Reference marks remain fixed after collection; query marks are fresh. Writing $[x]_0^1=\min(1,\max(0,x))$, the detection probability at rank $J$ is $[(N+1)\pi-J]_0^1$. Sharing gives every product a reference of length $N$.

\paragraph{Score Preparation.}
Detectors fitted on normal images, including InCTRL with its four fitting references, keep native scores and $N=B$. AnomalyCLIP, AdaCLIP and AnomalyVFM reserve one independent normal image per product to set their confidence-score origins before collection. These anchors count toward $B$, leaving $N=B-C$ pooled images (Supplement, Sec.~S1).

\subsection{False-Alarm Control}
For a collected reference $\mathcal C$, let $\theta_c(\mathcal C)$ be the normal alarm probability for product $c$. Its average over the planned product mix is
\begin{equation}
 P_{\mathcal C}=\sum_cw_c\theta_c(\mathcal C).
 \label{eq:normal-tail}
\end{equation}
The gaps between ordered normal scores give an exact distribution for $P_{\mathcal C}$. For $0<\pi<1$, write $(N+1)\pi=k+f$, where $k$ is the integer part and $0\leq f<1$. Then
\begin{equation}
 \begin{aligned}
 P_{\mathcal C}&\overset d=A_0+fA_1,\\
 (A_0,A_1,1-A_0-A_1)&\sim\mathrm{Dirichlet}(k,1,N-k).
 \end{aligned}
 \label{eq:reference-law}
\end{equation}
Here $A_0$ combines fully flagged probability gaps; $A_1$ is the next gap, flagged with probability $f$. Integer ranks recover Marques's coverage law~\cite{marques2025}. Supplement, Sec.~S1 derives the distribution and endpoint cases.

Conditional on $\mathcal C$, an all-normal shift has independent counts $D_c\sim\mathrm{Binomial}(m_c,\theta_c)$ with total mean $mP_{\mathcal C}$. Among all sets of $m$ independent binary decisions with total mean $mp$, let $T_m(p)$ be the largest probability of more than $h$ alarms. The comparison of Hoeffding~\cite{hoeffding1956} supplies a finite binomial calculation for this function. Averaging over the reference gives the shift guarantee:
\begin{equation}
 \Pr(D>h)\leq\mathcal B_N(\pi)
       :=\mathbb E[T_m(P_{\mathcal C})].
 \label{eq:shared-bound}
\end{equation}
Supplement, Sec.~S1 reduces $T_m$ to finitely many binomial tails and gives the numerical evaluation.

The bound accounts for reference uncertainty and different product distributions. A defect removes an opportunity for a false alarm, so the all-normal calculation also covers shifts containing defects. Choose the largest level meeting the inspection requirement:
\begin{equation}
 \pi_N=\max\{\pi\in[0,1]:\mathcal B_N(\pi)\leq\delta\}.
 \label{eq:level}
\end{equation}
Detection increases with $\pi$ at every rank. We evaluate upper sums, round the level down, and recheck its bound. Deployment sorts once and uses one rank lookup per part.

\paragraph{A Reference Reused Across Shifts.}
A factory may keep one reference for many shifts. Let $r(\mathcal C)=\Pr(D>h\mid\mathcal C)$ be its shift-exceedance probability. Choose $\eta$ as the allowed probability of collecting a reference with $r(\mathcal C)>\delta$. Define $H_m(p)=\Pr\{\mathrm{Binomial}(m,p)>h\}$. For $1\leq h<m$ and $0<\delta\leq H_m(h/m)$, let $H_m(u_\delta)=\delta$. At every fixed standard rank level,
\begin{equation}
 \sup_{F_1,\ldots,F_C}\Pr_{\mathcal C}\{r(\mathcal C)>\delta\}
 =\Pr\{P_{\mathcal C}>u_\delta\}.
 \label{eq:installed-plan}
\end{equation}
Under the fixed-score, independent-sampling model above, the reference law evaluates this probability exactly. Select the largest level satisfying both installation confidence and Eq.~\eqref{eq:level}. Supplement, Sec.~S3 proves the result and the minimum collection size for a prescribed detection probability on every product.

\paragraph{Production Counts.}
Declare $\kappa\geq1$ before collection, allowing each product's count to reach $\kappa$ times its planned count while total $m$ stays fixed. Replacing $T_m(P_{\mathcal C})$ with $T_m(\min\{1,\kappa P_{\mathcal C}\})$ covers this count set without changing collection (Supplement, Sec.~S1).

\paragraph{Detection with Separate References.}
With $n_c$ separate reference scores, a defect above every reference score has detection probability $a_c=\min\{1,(n_c+1)\pi_c\}$. Sharing replaces $n_c$ with $N$. We bound every independent product-reference allocation with $\sum_cn_c\leq B$ and arbitrary fixed levels satisfying Eq.~\eqref{eq:contract}. The experimental workload gives an 81.88\% recall ceiling at $B=105$.

\paragraph{Calibration Cost.}
Full detection above all normal scores needs at least 186 separate-reference images on the fifteen-product workload; 67 shared images suffice. Every shared rank rule with independent decisions needs at least 64. Separate calibration grows at least linearly with equally represented products; a native-score shared collection can remain fixed. These counts exclude detector fitting and independent score anchors (Supplement, Sec.~S2).

\paragraph{Product Requirements.}
Fix any retained products before calibration and preserve their separate references and levels. Convolving their count laws with the remaining pool's count bound selects the shared level at the same total budget (Supplement, Sec.~S5).

\paragraph{Planning the Collection.}
For detection $a$ at rank $J$, set $\pi=(J+a)/(N+1)$. The bound decreases with $N$, allowing integer search for the smallest feasible collection. Supplement, Sec.~S3 gives recall and installation planning.

\section{Experiments}\label{sec:experiments}
\begin{figure*}[t]
\centering
\includegraphics[width=\textwidth]{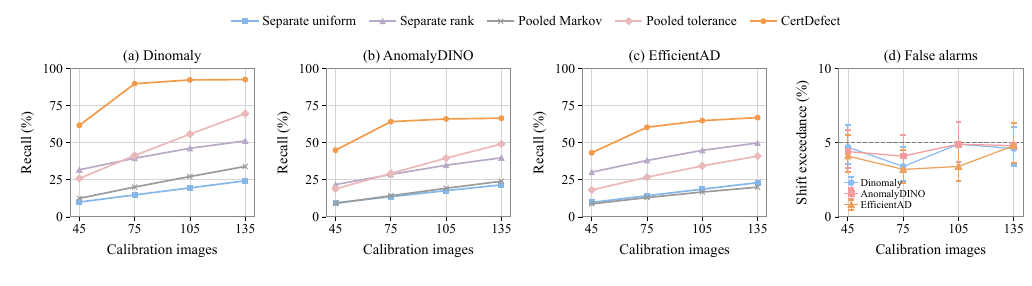}
\caption{Recall and false alarms at different collection budgets. Panels (a)--(c) compare all five calibration rules on three fixed visual detectors. Panel (d) gives the observed shift-exceedance frequencies and Wilson intervals for \method; the dashed line marks the five-percent target. Each point averages one thousand paired reference--shift draws.}
\label{fig:shared-results}
\end{figure*}
\paragraph{Datasets and Detectors.}
We evaluate fifteen MVTec AD products~\cite{mvtec} and twelve VisA products~\cite{visa}. They supply 467/962 original test-normal images and 1,258/1,200 defects, respectively. We fix the image scores of ten published detectors before calibration. AnomalyDINO, SubspaceAD and InCTRL use four normal fitting examples per product. Supplement, Sec.~S4 gives the model recipes. GLASS uses the authors' released weights, selected using their original test split. Additional DINOv2 nearest-neighbor evaluations cover MVTec AD~2~\cite{mvtecad2} and MPDD~\cite{mpdd} (Supplement, Sec.~S5).

\paragraph{Evaluation.}
Each shift has one hundred slots, with product counts determined from normal-image identities alone. We set $q=\delta=0.05$ and budgets of 45, 75, 105 and 135 images. Each of one thousand draws reserves common future images; references are drawn without replacement from the remainder. Pooled reference labels are independent with probabilities $m_c/m$. Calibration and future identities are disjoint, and every draw contributes to the mean. Disjoint sampling preserves the shift guarantee when inventory images are independently collected (Supplement, Proposition~2). Benchmark draws measure performance conditional on the stored images. Recall averages the randomized decision probability on all original defects, weighted by production counts. Exceedance means more than five false alarms. Reported intervals quantify reference--shift resampling of each fixed score collection. Models fitted with four images per product share the same fitting images across rules. Budget $B$ includes all additional score-centering and reference images.

\paragraph{Baselines.}
Separate uniform divides the collection evenly and selects the largest common level satisfying the exact convolution of product count laws. Separate rank planning allocates images to active products to maximize detection above their references, using only workload and inventory information. Pooled Markov uses level $\delta(h+1)/m$. Pooled tolerance combines a reference-tail probability with a binomial shift tail~\cite{wilks,batesoutlier}. The two pooled comparisons evaluate both native and normal-centered zero-shot scores; we report the stronger fixed configuration at each budget, with all reference costs included. Reference collection and decision levels depend on normal images, workload, and inventory. Supplement, Sec.~S4 gives the allocation family and tolerance calculation.

\subsection{Comparison with Existing Methods}
\begin{table*}[!t]
\centering
\caption{More detected defects at the same collection cost. MVTec AD and VisA recall (\%) with ten published visual detectors. The four bands use budgets $B=45,75,105,135$, fixed production counts and a five-percent shift-exceedance requirement. Zero-shot score references count toward $B$. Bold marks the best listed rule; underlining marks the strongest primary comparison. The pooled comparisons use their stronger native or centered score configuration. Table~\ref{tab:count-ablation} isolates the same-reference count comparison.}
\label{tab:shared-main}
\begingroup
\fontsize{9}{10.8}\selectfont
\setlength{\tabcolsep}{4pt}
\renewcommand{\arraystretch}{1.13}
\begin{tabularx}{\textwidth}{@{}p{100pt}|>{\centering\arraybackslash}X>{\centering\arraybackslash}X>{\centering\arraybackslash}X>{\centering\arraybackslash}X>{\centering\arraybackslash}X@{}}
\multicolumn{6}{l}{$B=45$ --- training-normal and four-reference models}\\[2pt]
\hline
Rule & \shortstack{Dinomaly\\\cite{dinomaly}} & \shortstack{INP-Former\\\cite{inpformer}} & \shortstack{GLASS\\\cite{glass}} & \shortstack{EfficientAD\\\cite{efficientad}} & \shortstack{AnomalyDINO\\\cite{anomalydino}}\\
\hline
$\bullet$ Separate uniform & 10.00 & 10.00 & 10.06 & 9.75 & 9.43\\
$\bullet$ Separate rank plan & \underline{31.75} & \underline{32.08} & \underline{33.22} & \underline{30.16} & \underline{21.77}\\
\hline
$\bullet$ Pooled Markov & 12.52 & 12.55 & 11.27 & 8.77 & 9.12\\
\rowcolor[rgb]{0.92941,0.94902,1.00000}
$\bullet$ Pooled tolerance & 25.92 & 25.98 & 23.34 & 18.16 & 18.89\\
\rowcolor[rgb]{0.72942,0.78432,1.00000}
$\bullet$ \method & \textbf{61.70} & \textbf{61.84} & \textbf{55.56} & \textbf{43.22} & \textbf{44.96}\\
\hline
\end{tabularx}
\par\medskip
\begin{tabularx}{\textwidth}{@{}p{100pt}|>{\centering\arraybackslash}X>{\centering\arraybackslash}X>{\centering\arraybackslash}X>{\centering\arraybackslash}X>{\centering\arraybackslash}X>{\centering\arraybackslash}X@{}}
\multicolumn{7}{l}{$B=45$ --- four-reference and zero-shot models}\\[2pt]
\hline
Rule & \shortstack{SubspaceAD\\\cite{subspacead}} & \shortstack{InCTRL\\\cite{inctrl}} & \shortstack{AnomalyCLIP\\\cite{anomalyclip}} & \shortstack{AdaCLIP\\\cite{adaclip}} & \shortstack{AnomalyVFM\\\cite{anomalyvfm}} & \shortstack{Mean\\(MVTec)}\\
\hline
$\bullet$ Separate uniform & 8.75 & 8.77 & 8.32 & 8.15 & 7.84 & 9.11\\
$\bullet$ Separate rank plan & \underline{16.97} & \underline{18.85} & \underline{15.78} & \underline{15.19} & \underline{13.31} & \underline{22.91}\\
\hline
$\bullet$ Pooled Markov & 7.02 & 6.25 & 4.34 & 4.30 & 5.27 & 8.14\\
\rowcolor[rgb]{0.92941,0.94902,1.00000}
$\bullet$ Pooled tolerance & 14.53 & 12.94 & 9.07 & 9.00 & 10.91 & 16.87\\
\rowcolor[rgb]{0.72942,0.78432,1.00000}
$\bullet$ \method & \textbf{34.59} & \textbf{30.80} & \textbf{21.50} & \textbf{21.33} & \textbf{18.86} & \textbf{39.44}\\
\hline
\end{tabularx}
\par\medskip
\begin{tabularx}{\textwidth}{@{}p{100pt}|>{\centering\arraybackslash}X>{\centering\arraybackslash}X>{\centering\arraybackslash}X>{\centering\arraybackslash}X>{\centering\arraybackslash}X@{}}
\multicolumn{6}{l}{$B=75$ --- training-normal and four-reference models}\\[2pt]
\hline
Rule & \shortstack{Dinomaly\\\cite{dinomaly}} & \shortstack{INP-Former\\\cite{inpformer}} & \shortstack{GLASS\\\cite{glass}} & \shortstack{EfficientAD\\\cite{efficientad}} & \shortstack{AnomalyDINO\\\cite{anomalydino}}\\
\hline
$\bullet$ Separate uniform & 14.81 & 14.82 & 14.94 & 14.27 & 13.63\\
$\bullet$ Separate rank plan & 39.52 & 40.10 & \underline{41.39} & \underline{38.02} & 28.57\\
\hline
$\bullet$ Pooled Markov & 20.12 & 20.34 & 18.04 & 13.01 & 14.25\\
\rowcolor[rgb]{0.92941,0.94902,1.00000}
$\bullet$ Pooled tolerance & \underline{41.37} & \underline{41.81} & 37.10 & 26.76 & \underline{29.30}\\
\rowcolor[rgb]{0.72942,0.78432,1.00000}
$\bullet$ \method & \textbf{89.76} & \textbf{90.18} & \textbf{80.46} & \textbf{60.43} & \textbf{64.18}\\
\hline
\end{tabularx}
\par\medskip
\begin{tabularx}{\textwidth}{@{}p{100pt}|>{\centering\arraybackslash}X>{\centering\arraybackslash}X>{\centering\arraybackslash}X>{\centering\arraybackslash}X>{\centering\arraybackslash}X>{\centering\arraybackslash}X@{}}
\multicolumn{7}{l}{$B=75$ --- four-reference and zero-shot models}\\[2pt]
\hline
Rule & \shortstack{SubspaceAD\\\cite{subspacead}} & \shortstack{InCTRL\\\cite{inctrl}} & \shortstack{AnomalyCLIP\\\cite{anomalyclip}} & \shortstack{AdaCLIP\\\cite{adaclip}} & \shortstack{AnomalyVFM\\\cite{anomalyvfm}} & \shortstack{Mean\\(MVTec)}\\
\hline
$\bullet$ Separate uniform & 12.45 & 12.40 & 11.72 & 11.52 & 10.97 & 13.15\\
$\bullet$ Separate rank plan & \underline{23.04} & \underline{23.67} & \underline{21.83} & \underline{18.07} & \underline{20.40} & \underline{29.46}\\
\hline
$\bullet$ Pooled Markov & 10.37 & 8.43 & 7.17 & 7.11 & 7.73 & 12.66\\
\rowcolor[rgb]{0.92941,0.94902,1.00000}
$\bullet$ Pooled tolerance & 21.32 & 17.33 & 14.79 & 14.66 & 15.90 & 26.03\\
\rowcolor[rgb]{0.72942,0.78432,1.00000}
$\bullet$ \method & \textbf{47.85} & \textbf{40.85} & \textbf{35.28} & \textbf{34.97} & \textbf{28.57} & \textbf{57.25}\\
\hline
\end{tabularx}
\par\medskip
\begin{tabularx}{\textwidth}{@{}l r *{5}{>{\centering\arraybackslash}X}@{}}
\multicolumn{7}{l}{VisA --- independent product collection}\\[2pt]
\hline
Detector & $B$ & \shortstack{Separate\\uniform} & \shortstack{Separate\\rank plan} & \shortstack{Pooled\\Markov} & \shortstack{Pooled\\tolerance} & \method\\
\hline
Dinomaly & 45 & 11.29 & \underline{28.49} & 9.64 & 19.96 & \textbf{47.51}\\
Dinomaly & 75 & 16.78 & \underline{38.35} & 14.94 & 30.72 & \textbf{68.22}\\
AnomalyDINO & 45 & 8.67 & \underline{16.62} & 3.40 & 7.04 & \textbf{16.75}\\
AnomalyDINO & 75 & 12.04 & \underline{20.91} & 4.72 & 9.69 & \textbf{22.79}\\
\hline
\end{tabularx}
\endgroup
\end{table*}
\begin{table*}[!t]
\centering
\ContinuedFloat
\caption{More detected defects at the same collection cost (continued). Budgets of 105 and 135 images; all settings and notation match the preceding bands.}
\begingroup
\fontsize{9}{10.8}\selectfont
\setlength{\tabcolsep}{4pt}
\renewcommand{\arraystretch}{1.13}
\begin{tabularx}{\textwidth}{@{}p{100pt}|>{\centering\arraybackslash}X>{\centering\arraybackslash}X>{\centering\arraybackslash}X>{\centering\arraybackslash}X>{\centering\arraybackslash}X@{}}
\multicolumn{6}{l}{$B=105$ --- training-normal and four-reference models}\\[2pt]
\hline
Rule & \shortstack{Dinomaly\\\cite{dinomaly}} & \shortstack{INP-Former\\\cite{inpformer}} & \shortstack{GLASS\\\cite{glass}} & \shortstack{EfficientAD\\\cite{efficientad}} & \shortstack{AnomalyDINO\\\cite{anomalydino}}\\
\hline
$\bullet$ Separate uniform & 19.55 & 19.60 & 19.79 & 18.71 & 17.72\\
$\bullet$ Separate rank plan & 46.24 & 46.95 & 48.33 & \underline{44.87} & 34.85\\
\hline
$\bullet$ Pooled Markov & 27.21 & 27.93 & 24.78 & 16.77 & 19.32\\
\rowcolor[rgb]{0.92941,0.94902,1.00000}
$\bullet$ Pooled tolerance & \underline{55.77} & \underline{57.24} & \underline{50.79} & 34.38 & \underline{39.60}\\
\rowcolor[rgb]{0.72942,0.78432,1.00000}
$\bullet$ \method & \textbf{92.29} & \textbf{91.60} & \textbf{82.25} & \textbf{64.89} & \textbf{66.01}\\
\hline
\end{tabularx}
\par\medskip
\begin{tabularx}{\textwidth}{@{}p{100pt}|>{\centering\arraybackslash}X>{\centering\arraybackslash}X>{\centering\arraybackslash}X>{\centering\arraybackslash}X>{\centering\arraybackslash}X>{\centering\arraybackslash}X@{}}
\multicolumn{7}{l}{$B=105$ --- four-reference and zero-shot models}\\[2pt]
\hline
Rule & \shortstack{SubspaceAD\\\cite{subspacead}} & \shortstack{InCTRL\\\cite{inctrl}} & \shortstack{AnomalyCLIP\\\cite{anomalyclip}} & \shortstack{AdaCLIP\\\cite{adaclip}} & \shortstack{AnomalyVFM\\\cite{anomalyvfm}} & \shortstack{Mean\\(MVTec)}\\
\hline
$\bullet$ Separate uniform & 16.09 & 15.85 & 14.97 & 14.71 & 13.83 & 17.08\\
$\bullet$ Separate rank plan & \underline{29.37} & \underline{30.18} & \underline{28.20} & \underline{24.10} & \underline{25.42} & \underline{35.85}\\
\hline
$\bullet$ Pooled Markov & 13.66 & 10.42 & 9.58 & 9.18 & 9.63 & 16.85\\
\rowcolor[rgb]{0.92941,0.94902,1.00000}
$\bullet$ Pooled tolerance & 28.01 & 21.37 & 19.65 & 18.83 & 19.75 & 34.54\\
\rowcolor[rgb]{0.72942,0.78432,1.00000}
$\bullet$ \method & \textbf{49.57} & \textbf{43.71} & \textbf{41.46} & \textbf{40.06} & \textbf{33.51} & \textbf{60.53}\\
\hline
\end{tabularx}
\par\medskip
\begin{tabularx}{\textwidth}{@{}p{100pt}|>{\centering\arraybackslash}X>{\centering\arraybackslash}X>{\centering\arraybackslash}X>{\centering\arraybackslash}X>{\centering\arraybackslash}X@{}}
\multicolumn{6}{l}{$B=135$ --- training-normal and four-reference models}\\[2pt]
\hline
Rule & \shortstack{Dinomaly\\\cite{dinomaly}} & \shortstack{INP-Former\\\cite{inpformer}} & \shortstack{GLASS\\\cite{glass}} & \shortstack{EfficientAD\\\cite{efficientad}} & \shortstack{AnomalyDINO\\\cite{anomalydino}}\\
\hline
$\bullet$ Separate uniform & 24.31 & 24.38 & 24.64 & 23.08 & 21.58\\
$\bullet$ Separate rank plan & 51.21 & 51.98 & 53.33 & \underline{49.80} & 39.84\\
\hline
$\bullet$ Pooled Markov & 34.01 & 35.19 & 30.96 & 20.01 & 24.02\\
\rowcolor[rgb]{0.92941,0.94902,1.00000}
$\bullet$ Pooled tolerance & \underline{69.59} & \underline{72.00} & \underline{63.35} & 40.96 & \underline{49.16}\\
\rowcolor[rgb]{0.72942,0.78432,1.00000}
$\bullet$ \method & \textbf{92.55} & \textbf{91.46} & \textbf{82.31} & \textbf{66.91} & \textbf{66.50}\\
\hline
\end{tabularx}
\par\medskip
\begin{tabularx}{\textwidth}{@{}p{100pt}|>{\centering\arraybackslash}X>{\centering\arraybackslash}X>{\centering\arraybackslash}X>{\centering\arraybackslash}X>{\centering\arraybackslash}X>{\centering\arraybackslash}X@{}}
\multicolumn{7}{l}{$B=135$ --- four-reference and zero-shot models}\\[2pt]
\hline
Rule & \shortstack{SubspaceAD\\\cite{subspacead}} & \shortstack{InCTRL\\\cite{inctrl}} & \shortstack{AnomalyCLIP\\\cite{anomalyclip}} & \shortstack{AdaCLIP\\\cite{adaclip}} & \shortstack{AnomalyVFM\\\cite{anomalyvfm}} & \shortstack{Mean\\(MVTec)}\\
\hline
$\bullet$ Separate uniform & 19.54 & 19.03 & 18.08 & 17.71 & 16.62 & 20.90\\
$\bullet$ Separate rank plan & \underline{34.76} & \underline{35.38} & \underline{33.63} & \underline{29.53} & \underline{29.56} & 40.90\\
\hline
$\bullet$ Pooled Markov & 16.71 & 12.17 & 11.58 & 11.38 & 11.54 & 20.76\\
\rowcolor[rgb]{0.92941,0.94902,1.00000}
$\bullet$ Pooled tolerance & 34.20 & 24.91 & 23.72 & 23.30 & 23.62 & \underline{42.48}\\
\rowcolor[rgb]{0.72942,0.78432,1.00000}
$\bullet$ \method & \textbf{50.03} & \textbf{45.63} & \textbf{43.26} & \textbf{42.41} & \textbf{35.58} & \textbf{61.67}\\
\hline
\end{tabularx}
\par\medskip
\begin{tabularx}{\textwidth}{@{}l r *{5}{>{\centering\arraybackslash}X}@{}}
\multicolumn{7}{l}{VisA --- independent product collection}\\[2pt]
\hline
Detector & $B$ & \shortstack{Separate\\uniform} & \shortstack{Separate\\rank plan} & \shortstack{Pooled\\Markov} & \shortstack{Pooled\\tolerance} & \method\\
\hline
Dinomaly & 105 & 22.04 & \underline{41.27} & 19.59 & 40.16 & \textbf{70.08}\\
Dinomaly & 135 & 27.25 & 45.47 & 24.34 & \underline{49.81} & \textbf{72.10}\\
AnomalyDINO & 105 & 15.06 & \underline{20.95} & 5.83 & 11.96 & \textbf{24.23}\\
AnomalyDINO & 135 & 17.98 & \underline{22.44} & 6.89 & 14.09 & \textbf{25.62}\\
\hline
\end{tabularx}
\endgroup
\end{table*}

\method\ reaches 92.29\% recall with Dinomaly at 105 calibration images (Table~\ref{tab:shared-main}). The best of the four primary baselines reaches 55.77\%, giving a 36.52-point gain. INP-Former and GLASS reach 91.60\% and 82.25\%. The identical shared collection gives 91.86\% with the integrated binomial/Markov comparison. Refining the count bound adds 0.43 points; sharing the collection accounts for the large improvement.

The shared rule improves mean recall across all forty-eight detector--dataset--budget settings. InCTRL keeps its original four-image fitting references and uses the full calibration budget. AnomalyCLIP, AdaCLIP and AnomalyVFM pay for fifteen independent score anchors within $B$, leaving ninety pooled images at $B=105$. Figure~\ref{fig:all-detectors} summarizes all ten detectors; Table~\ref{tab:shared-main} gives every budget.

Independent VisA evaluations retain each author's native score. At 105 images, Dinomaly reaches 70.08\% recall, gaining 28.81 points over the best primary baseline; AnomalyDINO gains 3.28 points. We also replace all four AnomalyDINO fitting images per product and recompute the visual scores on both datasets. The shared rule leads all five comparisons at every budget, including the same-reference count comparison (Supplement, Table~S6).

\begin{figure*}[t]
\centering
\includegraphics[width=\textwidth]{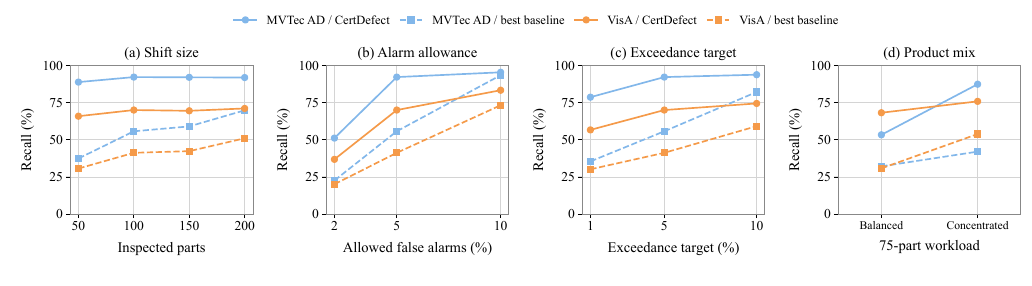}
\caption{Changing the inspection workload and alarm requirement. Panels vary (a) shift size, (b) the false-alarm allowance, (c) the allowed exceedance frequency, and (d) product proportions. The remaining settings are fixed in each panel. All comparisons use a 105-image budget. The dashed curves show the strongest primary baseline under each condition.}
\label{fig:workloads}
\end{figure*}

\subsection{Data Efficiency}
With only 75 images, Dinomaly reaches 89.76\% recall and INP-Former reaches 90.18\%. Both exceed the 81.88\% ceiling for every independent product-reference plan using 105 images. This uses 28.6\% fewer calibration images. AnomalyDINO and EfficientAD also outperform all four 105-image primary baselines with only 75 images.

The gain extends beyond any measured allocation. At 105 images, Dinomaly, INP-Former, and GLASS exceed the separate-reference ceiling by 10.41, 9.72, and 0.37 points. GLASS also exceeds the 75-image ceiling of 73.52\% by 6.94 points. This comparison covers arbitrary independent product allocations and fixed levels satisfying the same shift requirement. For balanced product counts, the corresponding 105-image ceiling is 72.16\%; the shared rule detects every defect above all normal scores. Supplement, Sec.~S2 gives the proof; Sec.~S5 reports intervals for the observed gaps.

\begin{table}[t]
\centering\small
\caption{One collection across more products. Recall (\%) with 45 additional calibration images and 75 inspection slots. Counts below fifteen average five predetermined nested product subsets; fifteen is one common endpoint. Every rule uses four fitting images per product and $q=\delta=0.05$.}
\label{tab:product-count}
\begin{tabular*}{\columnwidth}{@{\extracolsep{\fill}}rrrr@{}}
\toprule
Products & Best control & \textbf{\method} & Gain (pp)\\
\midrule
3 & 28.09 & \textbf{41.75} & \textbf{+13.66}\\
6 & 28.45 & \textbf{38.06} & \textbf{+9.61}\\
9 & 21.82 & \textbf{38.53} & \textbf{+16.71}\\
12 & 21.49 & \textbf{38.45} & \textbf{+16.96}\\
15 & 18.02 & \textbf{38.87} & \textbf{+20.85}\\
\bottomrule
\end{tabular*}
\end{table}

\paragraph{Number of Products.}
We fix the additional collection at 45 images and vary the number of products from three to fifteen. Five predetermined nested sets give twenty-one distinct settings, sharing the fifteen-product endpoint. The study keeps AnomalyDINO's four fitting images per product and uses disjoint reference and future images from the remaining training normals. Original test defects measure recall. The shared rule improves on the strongest primary baseline in all twenty-one settings, by 6.53--20.85 points (Table~\ref{tab:product-count}). With fifteen products, it more than doubles recall from 18.02\% to 38.87\% at the same additional collection cost.

\subsection{Ablation Studies}
\begin{table}[t]
\centering\fontsize{8.5}{10.2}\selectfont
\setlength{\tabcolsep}{2.5pt}
\caption{Sharing the collection and refining its count bound. Same-reference recall (\%). The comparison averages a binomial/Markov bound under the reference law. The proposed calculation uses the largest count tail at each fixed total mean. The Reuse column adds installation confidence $\eta=0.05$ to the shift requirement. All columns use identical reference identities.}
\label{tab:count-ablation}
\begin{tabular*}{\columnwidth}{@{\extracolsep{\fill}}lrrrrr@{}}
\toprule
Detector & $B$ & \shortstack{Binomial/\\Markov} & \method & Gain & Reuse\\
\midrule
Dinomaly & 45 & 59.44 & 61.70 & +2.26 & 37.24\\
Dinomaly & 75 & 89.32 & 89.76 & +0.44 & 59.61\\
Dinomaly & 105 & 91.86 & 92.29 & +0.43 & 80.46\\
Dinomaly & 135 & 92.38 & 92.55 & +0.17 & 86.93\\
INP-Former & 45 & 59.58 & 61.84 & +2.26 & 37.33\\
INP-Former & 75 & 89.89 & 90.18 & +0.28 & 60.25\\
INP-Former & 105 & 91.36 & 91.60 & +0.24 & 82.58\\
INP-Former & 135 & 91.34 & 91.46 & +0.12 & 88.16\\
AnomalyDINO & 45 & 43.31 & 44.96 & +1.64 & 27.14\\
AnomalyDINO & 75 & 63.69 & 64.18 & +0.49 & 42.21\\
AnomalyDINO & 105 & 65.68 & 66.01 & +0.33 & 57.13\\
AnomalyDINO & 135 & 66.22 & 66.50 & +0.28 & 61.26\\
\bottomrule
\end{tabular*}
\end{table}

\paragraph{Sharing, Count Calculation and Reference Reuse.}
We keep the shared normal reference fixed and replace the proposed count calculation with a pointwise binomial/Markov bound. Gains on Dinomaly, INP-Former, and AnomalyDINO are 1.64--2.26 points at 45 images and 0.24--0.43 points at 105 images. Both versions use the same shared collection, future identities, and randomizers. Table~\ref{tab:count-ablation} gives all four budgets and the stronger reference-reuse requirement. At 105 images, reuse retains 80.46\%, 82.58\% and 73.27\% recall for the three detectors. INP-Former exceeds the 81.88\% independent-reference ceiling with this stronger requirement.

\paragraph{Normal Score References.}
Supplement, Table~S3 compares native and centered confidence scores at equal total cost. AnomalyVFM's native shared design reaches 38.33\% at 105 images, above its fixed centered design's 33.51\%. InCTRL uses its full native reference. Supplement, Table~S5 gives every product's recall.

\paragraph{Product Requirements.}
This exploratory comparison selects retained products from the observed benchmark profiles. At 105 calibration images, retaining AnomalyDINO's separate rank rule for screw raises its recall from 5.65\% to 49.80\%, with line-wide recall increasing from 66.01\% to 67.74\%. Retaining rank and uniform rules for the two macaroni products on VisA raises their recall from 1.08\% and 0.86\% to 34.19\% and 4.60\%; line-wide recall changes from 24.23\% to 23.72\%. The remaining products share the collection. Supplement, Sec.~S5 reports the retained configurations and all budgets.

\subsection{Further Analysis}
\paragraph{False Alarms.}
Levels are selected from Eq.~\eqref{eq:shared-bound}. Observed exceedance frequencies across the forty-eight primary settings range from 2.9\% to 5.6\%. At 105 images, Dinomaly, INP-Former, and GLASS give frequencies of 4.9\%, 4.1\%, and 3.8\%; VisA Dinomaly gives 3.8\%. Paired intervals for all forty-eight primary comparisons appear in the supplement.

\paragraph{Workloads and Alarm Requirements.}
Figure~\ref{fig:workloads} covers eighteen Dinomaly settings: shifts of 50--200 parts, alarm allowances of 2--10\%, and exceedance targets of 1--10\%. Recall gains span 1.95--51.48 points. At the one-percent exceedance target, gains are 43.28 points on MVTec AD and 26.55 on VisA. Concentrating production on two products gives gains of 45.42 and 22.01 points. The supplement gives every setting and comparison.

One level also covers unknown product counts up to twenty percent above plan, with total shift size fixed. In a separate five-hundred-draw study, MVTec Dinomaly retains 89.35\% recall at the nominal mix; the same-reference binomial/Markov comparison gives 86.94\%. Across four detector--dataset pairs, the shared rule retains 90.9--97.3\% of its paired known-count recall. The supplement gives all count settings and comparisons.

\FloatBarrier
\section{Conclusion}
\method\ lets every inspection use the whole normal reference by sampling products according to the production schedule. We establish shift-level false-alarm control, exact confidence for reference reuse, and a detection advantage over independent product references. The shared collection substantially improves published visual detectors at the same calibration budget. Production planning can improve defect detection before any change to visual features.

\clearpage
\section*{LLM Usage Statement}
AI tools assisted with background research and coding.
{\small\bibliographystyle{ieeenat_fullname}\bibliography{references}}

\clearpage
\appendix
\setcounter{section}{0}
\setcounter{table}{0}
\setcounter{figure}{0}
\renewcommand{\thesection}{S\arabic{section}}
\renewcommand{\thetable}{S\arabic{table}}
\renewcommand{\thefigure}{S\arabic{figure}}
\renewcommand{\theHsection}{supp.\arabic{section}}
\renewcommand{\theHtable}{supp.\arabic{table}}
\renewcommand{\theHfigure}{supp.\arabic{figure}}
\section*{Supplementary Material}
\setlength{\abovedisplayskip}{3pt}
\setlength{\belowdisplayskip}{3pt}
\setlength{\abovedisplayshortskip}{2pt}
\setlength{\belowdisplayshortskip}{2pt}
\setlength{\jot}{1.5pt}
\section{Shared-reference guarantee}
\paragraph{Reference Distribution.}
Condition on the fitted score functions, any independently fitted transformations, and the declared workload. The calibration labels are independent and identically distributed (iid), with $L_i\overset{\rm iid}{\sim}\mathrm{Categorical}(w_1,\ldots,w_C)$, and the conditional score law is $S_i\mid L_i=c\sim F_c$. Thus $S_i$ are independent and identically distributed (iid) with distribution $F=\sum_cw_cF_c$. For ties, attach independent uniform marks $T_i$ and order scores lexicographically. The randomized probability transform gives
\begin{align*}
 Z_i&=F(S_i^-)+T_i\{F(S_i)-F(S_i^-)\},\\
 Z_i&\overset{\rm iid}{\sim}\mathrm{Unif}(0,1),\\
 Z_{(0)}&=0,\qquad Z_{(N+1)}=1,\\
 \Delta_j&=Z_{(N-j+1)}-Z_{(N-j)},\quad j=0,\ldots,N,\\
 (\Delta_0,\ldots,\Delta_N)&\sim\mathrm{Dirichlet}(1,\ldots,1).
\end{align*}
A fresh mixture-normal score has conditional probability $\Delta_j$ of having $j$ calibration scores above it. Write $t=(N+1)\pi=k+f$, with $k=\lfloor t\rfloor$ and $0\leq f<1$. Its alarm probability is
\begin{align*}
 P_{\mathcal C}&=\sum_{j=0}^N[t-j]_0^1\Delta_j=A_0+fA_1,\\
 A_0&=\sum_{j=0}^{k-1}\Delta_j,\qquad A_1=\Delta_k,\\
 (A_0,A_1,1-A_0-A_1)&\sim\mathrm{Dirichlet}(k,1,N-k),\\
 \mathbb EP_{\mathcal C}&=\pi.
\end{align*}
At $f=0$, aggregation gives $P_{\mathcal C}\sim\mathrm{Beta}(k,N+1-k)$. Zero-shape components are constants. Levels zero and one give constant decisions. This proves the shared-reference distribution.

Let $B_{\rm tot}$ be the total normal-image budget. For a zero-shot confidence score, let $a_c$ be its value on one independently collected normal image of product $c$. Define
\begin{align*}
 \epsilon&=10^{-12},\qquad \widetilde s=\min(1-\epsilon,\max(\epsilon,s)),\\
 \ell(s)&=\log\frac{\widetilde s}{1-\widetilde s},\qquad
 g_c(s;a_c)=\ell(s)-\ell(a_c),\\
 F_c^{\boldsymbol a}(t)&=\Pr\{g_c(S;a_c)\leq t\mid\boldsymbol a\},\\
 F_{\rm mix}^{\boldsymbol a}(t)&=\sum_cw_cF_c^{\boldsymbol a}(t),\qquad N=B_{\rm tot}-C.
\end{align*}
Conditional on $\boldsymbol a=(a_1,\ldots,a_C)$, the transformed score functions are fixed. The same mixture law and shift bound hold conditionally and after averaging over $\boldsymbol a$. Ties from clipping receive the independent marks above. The separate-reference comparison retains its full collection budget $B_{\rm tot}$.

\paragraph{Shift Guarantee.}
Given $\mathcal C$, let $\theta_c$ be the probability that a normal product-$c$ part is flagged. Independent future observations and decision randomizers give
\begin{align*}
 D&=\sum_c D_c,\qquad D_c\mid\mathcal C\sim\mathrm{Binomial}(m_c,\theta_c),\\
 \mathbb E[D\mid\mathcal C]&=\sum_cm_c\theta_c=mP_{\mathcal C}.
\end{align*}
For independent $X_i\sim\mathrm{Bernoulli}(u_i)$, define
\begin{equation*}
 T_m(p)=\max_{\substack{u_i\in[0,1]\\\sum_i u_i=mp}}
                  \Pr\!\left\{\sum_{i=1}^mX_i>h\right\}.
\end{equation*}
The conditional future probabilities are a feasible vector. Thus
\begin{align*}
 r(\mathcal C):=\Pr(D>h\mid\mathcal C)&\leq T_m(P_{\mathcal C}),\\
 \Pr(D>h)&\leq\mathbb E[T_m(P_{\mathcal C})].
\end{align*}

Choose a tail maximizer minimizing $\sum_i u_i^2$. Fixing all but two coordinates writes the tail as $a_0+b_0(u_i+u_j)+c_0u_iu_j$. Distinct interior probabilities require $c_0=0$ by stationarity at their fixed sum. Equalizing them preserves the maximum and decreases $\sum_i u_i^2$, a contradiction. Hence every interior probability is equal; the others are zero or one. With $r$ ones and $s$ equal probabilities, put
\begin{equation*}
 G_{r,s}(p)=\Pr\!\left\{\mathrm{Binomial}\!\left(s,\frac{mp-r}{s}\right)>h-r\right\}.
\end{equation*}
Write $a=h/m$, $b=(h+1)/m$ and $H_m(p)=\Pr\{\mathrm{Binomial}(m,p)>h\}$. The equal-mean binomial comparison and the reduction above give
\begin{equation*}
 T_m(p)=\begin{cases}
 H_m(p),&0\leq p\leq a,\\
 \displaystyle\max_{\substack{0\leq r\leq h\\h+1-r\leq s\leq m-r}}G_{r,s}(p),&a<p<b,\\
 1,&b\leq p\leq1.
 \end{cases}
\end{equation*}
The maximum uses integer $r,s$ and contains $(h+1)(m-h)$ candidates. Increasing Bernoulli probabilities and coupling their decisions with common uniforms gives
\begin{equation*}
 0\leq T_m(p_2)-T_m(p_1)\leq m(p_2-p_1),\qquad p_1\leq p_2.
\end{equation*}
For $h=0$, $T_m(p)=\min(1,mp)$. For $h=m-1$, the arithmetic--geometric mean inequality gives $T_m(p)=p^m$. When $h=m$, the exceedance probability is zero.

If only $m_c^0\leq m_c$ parts are normal, append independent $\mathrm{Bernoulli}(\theta_c)$ alarm opportunities in the remaining slots. The completed all-normal count dominates the actual false-alarm count. Both guarantees thus hold with the same threshold $h=\lfloor qm\rfloor$, where $m$ counts all inspected parts.

\paragraph{Numerical Evaluation.}
Let $Q_N(\pi,u)=\Pr(P_{\mathcal C}>u)$. For $0<k<N$ and $0<f<1$, condition on $A_0\sim\mathrm{Beta}(k,N+1-k)$. Then $A_1\mid A_0=(1-A_0)V$, with $V\sim\mathrm{Beta}(1,N-k)$. Put $\ell(u)=\max\{0,(u-f)/(1-f)\}$ and let $\mathrm B$ denote the beta function. Cancellation of the conditional beta density gives
\begin{align*}
 I(u)&=\int_{\ell(u)}^u z^{k-1}
       \left(\frac{f-u+(1-f)z}{f}\right)^{N-k}dz,\\
 Q_N(\pi,u)&=\overline F_{\mathrm{Beta}(k,N+1-k)}(u)
            +\frac{I(u)}{\mathrm B(k,N+1-k)}.
\end{align*}
Here $\overline F$ is the distribution's survival function. The integrand is a nonnegative polynomial of degree $N-1$. Gaussian integration with $\lceil N/2\rceil$ nodes evaluates it exactly in exact arithmetic. The end bands and integer ranks give
\begin{align*}
 k=0:\quad Q_N(\pi,u)&=(1-u/f)_+^N,\\
 k=N:\quad Q_N(\pi,u)&=1-\left(\left[\frac{u-f}{1-f}\right]_0^1\right)^N,\\
 f=0:\quad Q_N(\pi,u)&=\overline F_{\mathrm{Beta}(k,N+1-k)}(u).
\end{align*}

For the count expectation, write $Q(u)=Q_N(\pi,u)$ and
\begin{align*}
 L_0&=\int_0^a H_m'(u)Q(u)\,du-H_m(a)Q(a),\\
 H_m'(u)&=m\Pr\{\mathrm{Binomial}(m-1,u)=h\}.
\end{align*}
Partition $[a,b]$ at $u_i=a+i(b-a)/G$ and put $v_i=Q(u_{i-1})-Q(u_i)$. Monotonicity gives
\begin{gather*}
 L_0+Q(b)+\sum_{i=1}^G T_m(u_{i-1})v_i\leq\mathcal B_N(\pi),\\
 \mathcal B_N(\pi)\leq L_0+Q(b)+\sum_{i=1}^G T_m(u_i)v_i.
\end{gather*}
Their gap is at most $\{Q(a)-Q(b)\}/G$. We use $G=8192$. At the four evaluation budgets, the gap is below $1.2\times10^{-6}$. Each level is rounded down to six decimal places and its upper sum is checked again. Rational evaluation verifies the primary levels at all eight reference sizes. Each of the 8,193 grid nodes uses the complete finite tail maximum, and the remaining polynomial integral is evaluated exactly. For one product, the count law is the exact binomial mixture from Sec.~S2.

\paragraph{Production Counts.}
Keep the reference mixture $w_c=m_c/m$ fixed. Before collection, declare a set of actual future counts with $\sum_c m'_c=m$ and $m'_c\leq\kappa m_c$. Conditional on the reference, their average normal alarm probability satisfies
\begin{align*}
 P'_{\mathcal C}&=\sum_c\frac{m'_c}{m}\theta_c(\mathcal C)
 \leq\kappa P_{\mathcal C},\\
 \Pr(D>h\mid\mathcal C,\boldsymbol m')
 &\leq T_m(\min\{1,\kappa P_{\mathcal C}\}).
\end{align*}
One level selected before the actual counts are known therefore satisfies the shift requirement throughout the declared set when
\begin{equation*}
 \mathbb E[T_m(\min\{1,\kappa P_{\mathcal C}\})]\leq\delta.
\end{equation*}
The expectation uses the same Dirichlet reference law. Its numerical evaluation replaces $Q_N(\pi,u)$ by $Q_N(\pi,u/\kappa)$ in the preceding upper sums. At $\kappa=1$, it recovers the original bound. The same substitution applies to the binomial/Markov comparison. Product score distributions and the total shift size remain as specified in the inspection model.

\section{Detection with separate references}

Fix $M$ normal scores of one product, with independent continuous tie marks. A uniform permutation assigns $n$ reference and $m$ future roles, $n+m\leq M$. Let $K_j$ count future scores with exactly $j$ reference scores above them and set $K=(K_0,\ldots,K_n)$. All role sequences are equally likely, giving
\begin{gather*}
 \Pr\{K=\boldsymbol k\}=\binom{n+m}{n}^{-1},\quad\sum_jk_j=m,\\
 Q\sim\mathrm{Dirichlet}(1,\ldots,1),\qquad\\
 K\mid Q\sim\mathrm{Multinomial}(m,Q).
\end{gather*}
This mixture represents the same constant composition law. For $(n+1)\pi=k+f$, the alarm count has distribution
\begin{gather*}
 D\overset d=\mathrm{Binomial}(m,A_0+fA_1),\qquad \mathbb ED=m\pi,\\
 (A_0,A_1,1-A_0-A_1)\sim\mathrm{Dirichlet}(k,1,n-k).
\end{gather*}
Independent product role assignments and decision coins give independent counts. The following convolution and detection bound hold conditional on the complete normal-score inventory.

Condition on a fixed allocation and levels selected before the final calibration collections. Product references and future observations are independent across products. Each selected plan satisfies the shift requirement on the all-normal planned workload and uses $\sum_c n_c\leq B$ reference images. Write
\begin{align*}
 a_c&=\min\{1,(n_c+1)\pi_c\},\qquad
 A=\frac1m\sum_cm_ca_c,\\
 \mu_c&=m_c\pi_c,\qquad \mu=\sum_c\mu_c=\mathbb ED.
\end{align*}
The budget and Cauchy--Schwarz give
\begin{align*}
 \mu&\geq\sum_c\frac{m_ca_c}{n_c+1}
 \geq\frac{(\sum_c\sqrt{m_ca_c})^2}{B+C}.
\end{align*}
The shift requirement gives $\mu\leq h+(m-h)\delta=:L$.

The marginal product counts $D_c$ are independent and lie in $[0,m_c]$. Thus
\begin{align*}
 \operatorname{Var}(D)
 &\leq\sum_c(m_c\mu_c-\mu_c^2)
 \leq m_{\max}\mu-\mu^2/C.
\end{align*}
For $\mu>h$, Cantelli's inequality implies
\begin{align*}
 1-\delta\leq\Pr(D\leq h)
 &\leq\frac{\operatorname{Var}(D)}{\operatorname{Var}(D)+(\mu-h)^2},\\
 (\mu-h)^2
 &\leq\frac{\delta}{1-\delta}(m_{\max}\mu-\mu^2/C).
\end{align*}
Define
\begin{align*}
 \alpha&=1-\delta+\delta/C,\\
 \beta&=2h(1-\delta)+\delta m_{\max},\\
 \zeta&=(1-\delta)h^2,\\
 \mu_+&=\frac{\beta+\sqrt{\beta^2-4\alpha\zeta}}{2\alpha},\\
 \bar\mu&=\min\{m,L,\mu_+\}.
\end{align*}
The larger root satisfies $\mu_+\geq h$, so $\mu\leq\bar\mu$ also covers $\mu\leq h$.

Sort the workload counts as $b_1\geq\cdots\geq b_C$ and write $M_j=\sum_{i=1}^jb_i$, with $M_0=0$. For $M_j\leq mA\leq M_{j+1}$, put
\begin{equation*}
 g(A)=\sum_{i=1}^j\sqrt{b_i}+\sqrt{mA-M_j}.
\end{equation*}
Among vectors $x_c\in[0,m_c]$ with $\sum_cx_c=mA$, filling the largest capacities first majorizes every feasible vector. Concavity of the square root gives $\sum_c\sqrt{x_c}\geq g(A)$. Taking $x_c=m_ca_c$ yields
\begin{equation*}
 \boxed{\quad g(A)^2\leq\bar\mu(B+C).\quad}
\end{equation*}
The right side determines an upper bound on $A$ by monotone inversion. It applies to arbitrary fixed product sizes and levels. Independent planning may choose among plans that each satisfy the same risk requirement.

\begin{table}[t]
\centering\small
\caption{Detection bound for every separate-reference allocation. Hundred-part shifts, fifteen products, $h=5$, $\delta=0.05$. Shared detection uses the selected level in the main method. Defects are above all normal scores on the common scale.}
\label{tab:separate-bound}
\begin{tabular*}{\columnwidth}{@{\extracolsep{\fill}}lrrr@{}}
\toprule
Workload & Images & Separate upper & Shared\\
\midrule
Balanced & 75 & 63.14\% & 100.00\%\\
Balanced & 105 & 72.16\% & 100.00\%\\
Inventory-proportional & 75 & 73.52\% & 100.00\%\\
Inventory-proportional & 105 & 81.88\% & 100.00\%\\
\bottomrule
\end{tabular*}
\end{table}
For the balanced workload, ten products have seven slots and five have six; $\mu_+=6.4986887395$. For the evaluation workload, $m_{\max}=13$ and $\mu_+=7.1744487424$. The shared levels at 75 and 105 images are $0.016655$ and $0.018003$. Any actual defect rank is nonnegative, so $A$ also upper-bounds the weighted recall of each separate-reference plan.

\paragraph{Calibration Cost.}
Rank zero means that no marked reference score exceeds the query. Let $N_{\rm sep}(a)$ be the calibration budget of an independent product-reference plan whose weighted detection at rank zero is at least $a$. Inverting the preceding bound gives
\begin{equation*}
 N_{\rm sep}(a)\geq
 \left\lceil\frac{g(a)^2}{\bar\mu}-C\right\rceil.
\end{equation*}
At $a=1$, $g(1)=\sum_c\sqrt{m_c}$. The balanced and inventory-proportional workloads therefore require at least 216 and 186 images, respectively. A shared reference at the exact rank threshold $(N+1)\pi=1$ detects every defect above all normal scores. Applying the upper sums from Sec.~S1 with 16,384 intervals gives
\begin{align*}
 N=66:\quad 0.0516685&<\mathcal B_{66}(1/67)<0.0516692,\\
 N=67:\quad 0.0497127&<\mathcal B_{67}(1/68)<0.0497133.
\end{align*}
Thus 67 shared calibration images suffice under the same requirement. The two separate-reference lower bounds require at least 149 and 119 additional images, respectively. These counts exclude detector fitting and independent score anchors.

For a lower bound on the shared collection, consider any rule with fixed alarm probabilities $v_j\in[0,1]$ at reference rank $j$ and independent decision coins. Full rank-zero detection requires $v_0=1$. Take the admissible configuration $F_c=F$ for every product. Every future score above all reference scores is then flagged. Let $D_0$ count these scores. Among the $N+m$ exchangeable normal observations, $D_0>h$ means that the highest $h+1$ scores all have future roles. Thus
\begin{equation*}
 \Pr(D>h)\geq\Pr(D_0>h)
 =\frac{\binom{m}{h+1}}{\binom{N+m}{h+1}}.
\end{equation*}
At $m=100,h=5$, the ratio for $N=63$ is $7095550/141273567>1/20$. It decreases with $N$, so every such rule valid for all normal score distributions requires at least 64 images. Together with the 67-image guarantee above, the minimum shared collection lies between 64 and 67 images.

For the scaling result, fix $q,\delta\in(0,1)$, let $m_c=s$ for every product, and increase $C$. The preceding mean bound gives
\begin{align*}
 m&=Cs,\qquad \bar\mu\leq qm+O(\sqrt C),\\
 a_c\geq a\ \ \forall c\quad&\Longrightarrow\quad
 N_{\rm sep}\geq C\{a/q-1+o(1)\}.
\end{align*}
For a shared reference at $\pi=a/(N+1)$, let $Z\sim\mathrm{Beta}(1,N)$. Then $P_{\mathcal C}=aZ$. If $p<q$, the variance bound for independent binary decisions gives
\begin{equation*}
 T_m(p)\leq\frac{p(1-p)}{m(q-p)^2}\longrightarrow0.
\end{equation*}
If $p>q$, the binomial law gives $T_m(p)\geq H_m(p)\to1$. Dominated convergence yields, for $a>q$,
\begin{equation*}
 \mathcal B_N\!\left(\frac a{N+1}\right)
 \longrightarrow \Pr(aZ>q)=(1-q/a)^N.
\end{equation*}
Choose a fixed integer $N$ with $(1-q/a)^N<\delta$. For all sufficiently large $C$, this shared collection meets the shift requirement and gives rank-zero detection $a$ on every product. Thus separate calibration grows at least linearly in $C$ while a fixed shared collection suffices. Detector fitting and score anchors have separate costs.

\section{Sample Size}
\paragraph{Collection Size.}
For target rank $J$ and detection $a$, set $t=J+a$ and $\pi_N=t/(N+1)$. Take independent unit-scale gamma variables
\begin{gather*}
 G_J\sim\Gamma(J,1),\qquad G_1\sim\Gamma(1,1),\\
 G_{N-J}\sim\Gamma(N-J,1).
\end{gather*}
Omit variables with zero shape. The shared-reference law gives
\begin{equation*}
 P_N=\frac{G_J+aG_1}{G_J+G_1+G_{N-J}}.
\end{equation*}
Couple $G_{N+1-J}=G_{N-J}+E$ with independent $E\sim\mathrm{Exp}(1)$. Then $P_{N+1}\leq P_N$. The expectation of the increasing function $T_m$ and the installed-reference tail decrease. Integer search gives the minimum collection for the stated detection rank:
\begin{equation*}
 N^*=\min\!\left\{N\geq\max(1,J):
 \mathcal B_N\!\left(\frac{J+a}{N+1}\right)\leq\delta\right\}.
\end{equation*}

\paragraph{Confidence for Reference Reuse.}
Define $H_m(p)=\Pr\{\mathrm{Binomial}(m,p)>h\}$ and $Q_N(\pi,u)=\Pr(P_{\mathcal C}>u)$, as in Sec.~S1. The next result gives the exact worst-case probability of collecting a reference whose shift risk exceeds $\delta$.

\begin{proposition}[Exact installation calibration]\label{prop:installed-minimum}
Let $1\leq h<m$ and $0<\delta\leq H_m(h/m)$, and let $u_\delta$ be the unique root of $H_m(u_\delta)=\delta$. For every fixed standard rank level $\pi\in[0,1]$ and $N\geq1$ references,
\begin{equation*}
 \sup_{F_1,\ldots,F_C}\Pr_{\mathcal C}\{r(\mathcal C)>\delta\}
       =Q_N(\pi,u_\delta).
\end{equation*}
The score laws and level are fixed before collection. The installed state $\mathcal C$ includes persistent reference tie marks and independently fixed score preprocessing. Future observations, query tie marks and decision coins are conditionally independent.

For $a\in(u_\delta,1]$ and $\pi=a/(N+1)$, the gate flags with probability $a$ when no reference score exceeds the query (rank zero), and is silent elsewhere. Its exact worst-case installation failure is $(1-u_\delta/a)^N$. For $\eta\in(0,1)$, the minimum reference size is $\lceil\log\eta/\log(1-u_\delta/a)\rceil$. This minimum also applies when each decision uses only the product, its reference rank and an independent coin, with rank-zero alarm probability at least $a$ for every product at every installation.
\end{proposition}
\begin{proof}
On $P_{\mathcal C}\leq u_\delta\leq h/m$, Sec.~S1 gives
\begin{equation*}
 r(\mathcal C)\leq T_m(P_{\mathcal C})
 =H_m(P_{\mathcal C})\leq\delta.
\end{equation*}
Thus installation failure is at most $\Pr(P_{\mathcal C}>u_\delta)=Q_N(\pi,u_\delta)$.

For attainment, choose every $F_c$ equal to one fixed continuous law before drawing the reference. At every fixed level, each product then has conditional alarm probability $P_{\mathcal C}$, so $D\mid\mathcal C\sim\mathrm{Binomial}(m,P_{\mathcal C})$. Strict monotonicity of $H_m$ makes $r(\mathcal C)>\delta$ equivalent to $P_{\mathcal C}>u_\delta$. This fixed law attains the upper bound for every workload and level, including the constant endpoint rules.

At rank zero, $P_{\mathcal C}=a\Delta$, where the marked mixture's top gap $\Delta\sim\mathrm{Beta}(1,N)$. Its survival probability is $(1-u_\delta/a)^N$. Taking logarithms gives the integer minimum; equality with $\eta$ is feasible. A rule with the stated per-product rank-zero floor stochastically dominates this gate under common query coins, proving necessity for that family. 
\end{proof}

\paragraph{Why the Detection Floor Is Per Product.}
A workload-average floor admits another allocation. Take $C=m$ one-slot products and predetermine $h$ products to always alarm, leaving the others silent. At every installation, weighted rank-zero detection is $a=h/m$ and $D\leq h$, giving zero installation failure. For $\delta<H_m(h/m)$, one has $u_\delta<a$. The positive collection minimum above consequently requires its stated per-product floor. The minimum concerns independent decisions based on each query's own rank.

The resulting collection size is
\begin{equation*}
 N_{\rm installed}=\left\lceil\frac{\log\eta}
 {\log(1-u_\delta/a)}\right\rceil.
\end{equation*}
At this integer, a successful marginal upper-sum check also proves the exact minimum for the combined marginal and installation requirements in the stated rank family. The independent-product ceiling remains applicable when both requirements are enforced. 

For $m=100$, $h=5$ and $\delta=\eta=0.05$, the root is $u_\delta\approx0.026449713$. Detection targets $a=0.9$ and $a=1$ give minima of 101 and 112 references, respectively. At their precise levels $\pi=a/(N+1)$, rational checks give marginal bounds below $0.01314$ and $0.01336$, respectively. Both collections meet the marginal requirement.

\paragraph{Single-Product Collection.}
For one product, the exact shift risk is $B_N(\pi)=\mathbb E H_m(P_{\mathcal C})$ by Sec.~S2; installation failure is $Q_N(\pi,u_\delta)$. Figure~S1(a) sets $m=100$, $q=\delta=\eta=0.05$, and detection $a=0.9$ above the reference. Per-part calibration needs $\lceil a/q-1\rceil=17$ images. The searches above give 57 for shift control and 101 for reference reuse, also satisfying shift control.

\paragraph{Exact Arithmetic for Installation Plans.}
The installation probability can be checked with rational arithmetic. Bracket the root by rational numbers $u_-\leq u_\delta\leq u_+$, using exact integer comparisons of $H_m(u_-)$ and $H_m(u_+)$ with $\delta$. Monotonicity makes $Q_N(\pi,u_-)$ an upper bound on installation failure. For rank-zero target $a$, the two rational comparisons
\begin{align*}
 (1-u_-/a)^N&\leq\eta,\\
 (1-u_+/a)^{N-1}&>\eta
\end{align*}
establish the exact minimum integer without evaluating a logarithm.

The marginal requirement has a convenient sufficient rational check. Using $T_m(p)=H_m(p)$ for $p\leq h/m$ and $T_m(p)\leq1$ gives
\begin{equation*}
 \mathcal B_N(\pi)\leq\mathbb E[H_m(P_{\mathcal C})]
             +Q_N(\pi,h/m).
\end{equation*}
The piecewise-polynomial survival function in Sec.~S1 evaluates this sufficient bound by rational integration.

\begin{table}[t]
\centering\fontsize{8.5}{10}\selectfont
\setlength{\tabcolsep}{2pt}
\caption{Decision levels and count bounds for shared references. The shift has one hundred normal parts, with $q=\delta=0.05$. Both rules use the same reference scores.}
\label{tab:levels}
\begin{tabular}{rrrrr}
\toprule
$N$ & \multicolumn{2}{c}{Decision level} & \multicolumn{2}{c}{Count bound}\\
 & Tolerance & \method & Tolerance & \method\\
\midrule
45 & 0.006213 & 0.014788 & 0.04999899 & 0.04999405\\
75 & 0.006168 & 0.016655 & 0.04998735 & 0.04999653\\
105 & 0.006149 & 0.018003 & 0.04998449 & 0.04999290\\
135 & 0.006139 & 0.019727 & 0.04999107 & 0.04999408\\
\bottomrule
\end{tabular}
\end{table}

\begin{figure*}[t]
\centering
\includegraphics[width=.85\textwidth]{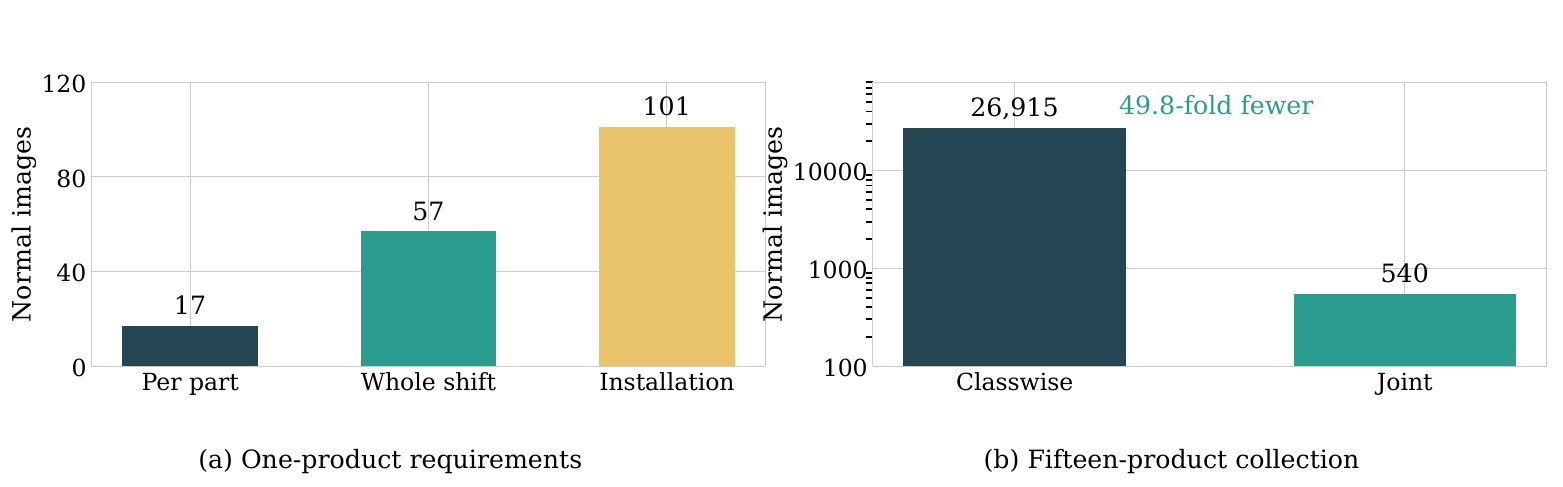}
\caption{Normal-image collection requirements. Left: one product, ninety-percent detection above the reference, under per-part, per-shift and reference-reuse requirements. Right: fifteen products, comparing separate product-level any-alarm requirements with a joint shift allowance of five false alarms. The two right-hand bars use the events stated here. Shift size is one hundred and the exceedance target is five percent.}
\label{fig:collection-plans}
\end{figure*}

\section{Experimental Details}
\paragraph{Visual detectors.}
Dinomaly uses the authors' released twenty-thousand-iteration multi-class model, a base DINOv2 backbone with register tokens, and its original reconstruction blocks. INP-Former uses the released multi-class base model with six learned normal prototypes. Both resize images to 448 and crop to 392. Their image scores average the top 655 pixels after the author anomaly map is resized to 256 and Gaussian-smoothed. GLASS uses the released product-specific models, a wide ResNet-50 backbone, and its maximum patch-discriminator score at crop size 288. AnomalyDINO uses a small DINOv2 backbone, resolution 448, four normal fitting images per product, normalized Euclidean nearest-neighbor distances, and the author's top-one-percent image score. Its fitting images come from the original training split. EfficientAD uses the small model, 35,000 updates per product, seed 42, and the source's default setting without the ImageNet penalty. A deterministic 90/10 split of original training normals supplies optimization and validation images. Teacher statistics use the optimization subset; map normalization uses the validation subset. The final checkpoint uses the maximum map value as its image score. SubspaceAD uses the authors' small-backbone configuration at resolution 448, four training-normal references per product, and the mean features of layers four and five from the end. Its two augmentation passes fit principal components retaining 99\% of variance. The author reconstruction map is resized, Gaussian-smoothed, and reduced to its top-one-percent mean. All comparisons use the same fitting references within a detector row.

InCTRL uses the released VisA-trained model, a base CLIP visual backbone, input size 240, and four provided normal image references per product. Those references match original MVTec training images and are disjoint from all test images. AnomalyCLIP uses the released VisA-trained prompt model with a large CLIP backbone, input size 518, and its native global anomaly probability. AdaCLIP uses the released VisA/ClinicDB-trained model, input size 518, and its native image anomaly score. AnomalyVFM uses the released large DINOv2 model at input size 672 and its sigmoid image head. All three zero-shot networks are frozen. Their score centering uses fifteen independent normal images included in the collection budget; the shared reference contains the remaining images. InCTRL uses no additional score anchor, giving $N=B$. AnomalyCLIP, AdaCLIP and AnomalyVFM use $N=B-15$. Separate comparisons retain the full budget. Pooled Markov and tolerance use the stronger native or anchored configuration at each budget; AnomalyVFM uses their native configuration.

GLASS's public training code selects its best models using image- and pixel-ranking accuracy on the original test split. We use the released best-model files and compare calibration rules on their fixed benchmark scores. Sec.~S2 applies to this fixed score collection.

\paragraph{Disjoint image roles.}
Each repeat starts with an independent permutation of the original test-normal identities within every product. Its first $m_c$ identities supply the common future shift. Calibration images come from the remainder. For centered zero-shot scores, the first unused identity of each product supplies its independent normal score reference. The shared pool uses the first $B-C$ labels of the common categorical draw and excludes those reference identities. Every fixed score configuration shares its query ranks across the three pooled count rules. Separate-reference comparisons use their declared allocations on the same remaining permutations and keep the full budget $B$. All rules share query tie marks and decision randomizers. No defective image enters reference collection, level selection, or the separate rank objective.

For a collection larger than a product's remaining inventory, the original repeat is retained and the rule makes no alarm decisions. This predeclared action contributes zero detection and zero false alarms. The three smaller MVTec AD budgets have no such repeats. At 135 images, nine native-score collections and eleven centered-score collections out of the thousand draws are unavailable. VisA has no unavailable collections at any budget. Unavailable draws remain in every reported mean. The theorem in Sec.~S1 uses independent production samples; benchmark exceedance is measured under the disjoint finite-inventory protocol described here.

\paragraph{Separate-reference comparisons.}
For product $c$, its marginal count probability at a fixed level is
\begin{equation*}
 g_c(d)=\mathbb E\!\left[\binom{m_c}{d}P_c^d(1-P_c)^{m_c-d}\right].
\end{equation*}
Independent references give total-count generating function
\begin{equation*}
 G(z)=\prod_c\sum_{d=0}^{m_c}g_c(d)z^d,\qquad
 \Pr(D>h)=\sum_{d>h}[z^d]G(z).
\end{equation*}
Uniform allocation uses the largest common level whose convolution tail is at most $\delta$. Separate rank planning enumerates active subsets from descending-workload prefixes, ascending-workload prefixes, and every cyclic prefix of the category order. Duplicate subsets are removed. For each subset, water-filling allocates the available budget with product inventory capacities. Inactive products remain silent. Active products have levels $\pi_c=\rho/(n_c+1)$; bisection chooses the largest $\rho\in[0,1]$ satisfying the exact convolution tail. Downward rounding and reevaluation give the final levels. The selected profile maximizes $\sum_cw_c\min\{1,(n_c+1)\pi_c\}$ over this family. At budgets 45, 75, 105, and 135, the MVTec AD family contains 213, 193, 170, and 150 distinct profiles.

\paragraph{Pooled tolerance comparison.}
For each $p_0\leq h/m$, the conditional bound on $P_{\mathcal C}\leq p_0$ is $H_m(p_0)$, and the remaining region has bound one. Thus
\begin{align*}
 \Pr(D>h)&\leq H_m(p_0)\Pr(P_{\mathcal C}\leq p_0)
                        +\Pr(P_{\mathcal C}>p_0)\\
 &=H_m(p_0)+(1-H_m(p_0))Q_N(\pi,p_0).
\end{align*}
We minimize this expression over the cutoff and combine it with the Markov bound. A grid followed by bounded scalar refinement selects the cutoff. The resulting largest level is rounded down and its bound checked again. This comparison receives the same normal collection as the proposed integrated calculation.

\paragraph{Uncertainty in the plotted rates.}
The shift-frequency intervals use the Wilson binomial interval with $z=1.959963984$. They describe Monte Carlo variation over reference--shift draws of the fixed score collection.  Recall averages the gate's exact randomized decision probability on every defective image; it adds no decision-sampling noise.

\paragraph{Comparison on the same shared reference.}
Let $H_m(p)=\Pr\{\mathrm{Binomial}(m,p)>h\}$. The integrated binomial/Markov comparison uses
\begin{equation*}
 C_m(p)=\begin{cases}
 H_m(p),&p\leq h/m,\\
 mp/(h+1),&h/m<p<(h+1)/m,\\
 1,&p\geq(h+1)/m.
 \end{cases}
\end{equation*}
It selects the largest level with $\mathbb E C_m(P_{\mathcal C})\leq\delta$. Replacing $C_m$ with $T_m$ changes only the count bound. The two rules share reference images, future identities, tie marks and decision randomizers. The reuse rule additionally requires $Q_N(\pi,u_\delta)\leq\eta$. This condition determines the same C and T level in all forty-eight measured settings. Table~\ref{tab:complete-count-comparison} gives every model and budget.

\paragraph{Score preparation.}
Table~\ref{tab:score-centering} compares native and centered confidence scores at equal total cost. The log-odds transformation is defined in Sec.~S1.
\begin{table}[t]
\centering\fontsize{8.5}{10.2}\selectfont
\setlength{\tabcolsep}{3pt}
\caption{Normal score references for zero-shot confidences. Recall (\%) at the same total cost. Centering uses one independent normal per product, included in $B$. Native and centered results use the same future image identities.}
\label{tab:score-centering}
\begin{tabular*}{\columnwidth}{@{\extracolsep{\fill}}lrrrr@{}}
\toprule
Visual detector & $B$ & Native & Centered & Gain\\
\midrule
AnomalyCLIP & 45 & 18.42 & 21.50 & +3.09\\
AnomalyCLIP & 75 & 26.15 & 35.28 & +9.12\\
AnomalyCLIP & 105 & 27.07 & 41.46 & +14.38\\
AnomalyCLIP & 135 & 27.60 & 43.26 & +15.66\\
AdaCLIP & 45 & 4.25 & 21.33 & +17.08\\
AdaCLIP & 75 & 5.84 & 34.97 & +29.12\\
AdaCLIP & 105 & 6.14 & 40.06 & +33.92\\
AdaCLIP & 135 & 6.26 & 42.41 & +36.15\\
AnomalyVFM & 45 & 25.97 & 18.86 & -7.11\\
AnomalyVFM & 75 & 36.35 & 28.57 & -7.78\\
AnomalyVFM & 105 & 38.33 & 33.51 & -4.82\\
AnomalyVFM & 135 & 39.62 & 35.58 & -4.04\\
\bottomrule
\end{tabular*}
\end{table}

For MVTec AD, alphabetically ordered product counts are $(4,12,5,6,4,8,7,5,6,9,7,3,13,4,7)$. For VisA in the order candle, capsules, cashew, chewinggum, fryum, macaroni1, macaroni2, pcb1--pcb4 and pipe\_fryum, they are $(11,6,6,5,5,11,10,10,10,11,10,5)$. Counts use normal-image inventories alone.

\paragraph{Disjoint sampling from an independently collected inventory.}
The following result connects the production model to the benchmark's role assignment. Let product $c$ supply $M_c$ independent normal observations from $F_c$, independently across products. Fix the workload and score functions independently of these observations. Generate reference labels and assign distinct reference, future and score-anchor roles independently of their values. A shortage makes every decision silent.

\begin{proposition}[Disjoint role assignment]\label{prop:disjoint-sampling}
Under this collection model, the shared rule satisfies
\begin{equation*}
 \Pr\{D>h\}\leq\mathcal B_N(\pi),
\end{equation*}
where the probability includes collection of the normal inventories and subsequent role assignment.
\end{proposition}
\begin{proof}
For each product, construct an infinite iid sequence from $F_c$. Its first $M_c$ values form the inventory. An independent permutation preserves their joint law, so distinct selected roles have the same law as distinct positions of this sequence. Use the first $m_c$ positions for the future, the next positions for any independent score anchors, and the following $N_c$ positions for the shared reference. The label counts $N_c$ are generated independently of these values. Extend the sequence whenever more than $M_c$ positions are requested. The unrestricted construction is exactly the independent-mixture reference model in Sec.~S1, conditional on any score anchors. On every successful collection, the finite and unrestricted gates agree. On a shortage, the finite rule has $D=0$. Coupling therefore gives $D_{\rm finite}\leq D_{\rm unrestricted}$, and averaging the bound from Sec.~S1 proves the result.
\end{proof}

Fixing an already observed inventory gives a conditional performance distribution. For normal inventories $\{0,2\}$ and $\{1,3\}$, take one future image per product, one reference, $h=1$ and $\pi=1/2$. Select each future image uniformly, then select the reference product with probability $1/2$ and use its remaining image. Both future images exceed the reference with probability $1/4+1/8=3/8$; the independent-reference bound is $\mathbb E P_{\mathcal C}^2=1/3$. Our resampling intervals describe this conditional benchmark performance. Reference reuse in production uses fresh independent parts, as specified in Sec.~S3.

\section{Additional Experiments}
\paragraph{Complete comparisons.}
Table~\ref{tab:complete-count-comparison} separates the shared collection, the count calculation and reference reuse. At $B=105$, the INP-Former reuse rule gives 82.58\% recall, with a 95\% fixed-score resampling interval of $[82.31,82.84]$. The independent-reference ceiling is 81.88\%. The final column reports every primary gain and paired interval. At $B=105$, the intervals for the gaps above the independent-reference ceiling are $[10.21,10.61]$, $[9.55,9.89]$ and $[0.18,0.56]$ points for Dinomaly, INP-Former and GLASS.
\begin{table*}[t]
\centering\fontsize{8.5}{10.2}\selectfont
\setlength{\tabcolsep}{3pt}
\caption{Complete same-reference comparison, recall (\%). Shared B/M integrates the binomial/Markov bound. Shared T integrates the extremal count bound. Reuse adds installation confidence $\eta=0.05$. The last column gives the gain over the strongest of the four primary baselines, with its 95\% paired resampling interval. All columns use the same total calibration cost. All forty-eight settings include the same-reference comparison.}
\label{tab:complete-count-comparison}
\begin{tabular*}{\textwidth}{@{\extracolsep{\fill}}llrrrrrr@{}}
\toprule
Detector & Dataset & $B$ & $N$ & Shared B/M & Shared T & Reuse & Gain [95\% interval]\\
\midrule
Dinomaly & MVTec AD & 45 & 45 & 59.44 & 61.70 & 37.24 & +29.95 [29.69, 30.21]\\
Dinomaly & MVTec AD & 75 & 75 & 89.32 & 89.76 & 59.61 & +48.39 [48.23, 48.55]\\
Dinomaly & MVTec AD & 105 & 105 & 91.86 & 92.29 & 80.46 & +36.52 [36.27, 36.77]\\
Dinomaly & MVTec AD & 135 & 135 & 92.38 & 92.55 & 86.93 & +22.96 [22.55, 23.37]\\
\addlinespace[1pt]
INP-Former & MVTec AD & 45 & 45 & 59.58 & 61.84 & 37.33 & +29.76 [29.58, 29.93]\\
INP-Former & MVTec AD & 75 & 75 & 89.89 & 90.18 & 60.25 & +48.36 [48.26, 48.46]\\
INP-Former & MVTec AD & 105 & 105 & 91.36 & 91.60 & 82.58 & +34.36 [34.20, 34.52]\\
INP-Former & MVTec AD & 135 & 135 & 91.34 & 91.46 & 88.16 & +19.46 [19.24, 19.68]\\
\addlinespace[1pt]
GLASS & MVTec AD & 45 & 45 & 53.53 & 55.56 & 33.54 & +22.33 [22.11, 22.56]\\
GLASS & MVTec AD & 75 & 75 & 80.08 & 80.46 & 53.45 & +39.07 [38.80, 39.35]\\
GLASS & MVTec AD & 105 & 105 & 81.97 & 82.25 & 73.27 & +31.46 [31.32, 31.61]\\
GLASS & MVTec AD & 135 & 135 & 82.14 & 82.31 & 78.16 & +18.96 [18.74, 19.19]\\
\addlinespace[1pt]
EfficientAD & MVTec AD & 45 & 45 & 41.64 & 43.22 & 26.09 & +13.06 [12.45, 13.67]\\
EfficientAD & MVTec AD & 75 & 75 & 59.46 & 60.43 & 38.56 & +22.41 [21.66, 23.16]\\
EfficientAD & MVTec AD & 105 & 105 & 64.12 & 64.89 & 49.60 & +20.02 [19.52, 20.52]\\
EfficientAD & MVTec AD & 135 & 135 & 66.50 & 66.91 & 55.64 & +17.11 [16.61, 17.61]\\
\addlinespace[1pt]
AnomalyDINO & MVTec AD & 45 & 45 & 43.31 & 44.96 & 27.14 & +23.18 [22.80, 23.56]\\
AnomalyDINO & MVTec AD & 75 & 75 & 63.69 & 64.18 & 42.21 & +34.88 [34.69, 35.07]\\
AnomalyDINO & MVTec AD & 105 & 105 & 65.68 & 66.01 & 57.13 & +26.41 [26.18, 26.64]\\
AnomalyDINO & MVTec AD & 135 & 135 & 66.22 & 66.50 & 61.26 & +17.35 [17.10, 17.59]\\
\addlinespace[1pt]
SubspaceAD & MVTec AD & 45 & 45 & 33.32 & 34.59 & 20.88 & +17.62 [17.13, 18.11]\\
SubspaceAD & MVTec AD & 75 & 75 & 47.16 & 47.85 & 30.72 & +24.81 [24.30, 25.32]\\
SubspaceAD & MVTec AD & 105 & 105 & 49.15 & 49.57 & 40.41 & +20.20 [19.72, 20.68]\\
SubspaceAD & MVTec AD & 135 & 135 & 49.66 & 50.03 & 43.63 & +15.27 [14.77, 15.77]\\
\addlinespace[1pt]
Dinomaly & VisA & 45 & 45 & 45.78 & 47.51 & 28.68 & +19.02 [18.52, 19.53]\\
Dinomaly & VisA & 75 & 75 & 67.44 & 68.22 & 44.26 & +29.87 [29.29, 30.45]\\
Dinomaly & VisA & 105 & 105 & 69.54 & 70.08 & 57.94 & +28.81 [28.30, 29.33]\\
Dinomaly & VisA & 135 & 135 & 71.64 & 72.10 & 63.54 & +22.28 [21.91, 22.66]\\
\addlinespace[1pt]
AnomalyDINO & VisA & 45 & 45 & 16.14 & 16.75 & 10.11 & +0.13 [-0.34, 0.59]\\
AnomalyDINO & VisA & 75 & 75 & 22.18 & 22.79 & 13.97 & +1.88 [1.35, 2.41]\\
AnomalyDINO & VisA & 105 & 105 & 23.86 & 24.23 & 17.25 & +3.28 [2.85, 3.71]\\
AnomalyDINO & VisA & 135 & 135 & 25.32 & 25.62 & 19.68 & +3.18 [2.80, 3.56]\\
\addlinespace[1pt]
InCTRL & MVTec AD & 45 & 45 & 29.67 & 30.80 & 18.59 & +11.95 [11.21, 12.69]\\
InCTRL & MVTec AD & 75 & 75 & 39.73 & 40.85 & 24.97 & +17.18 [16.43, 17.92]\\
InCTRL & MVTec AD & 105 & 105 & 43.01 & 43.71 & 30.82 & +13.53 [12.80, 14.26]\\
InCTRL & MVTec AD & 135 & 135 & 44.97 & 45.63 & 34.44 & +10.25 [9.62, 10.88]\\
\addlinespace[1pt]
AnomalyCLIP & MVTec AD & 45 & 30 & 20.72 & 21.50 & 12.99 & +5.72 [5.32, 6.13]\\
AnomalyCLIP & MVTec AD & 75 & 60 & 33.98 & 35.28 & 21.29 & +13.45 [12.73, 14.17]\\
AnomalyCLIP & MVTec AD & 105 & 90 & 40.85 & 41.46 & 28.34 & +13.25 [12.65, 13.86]\\
AnomalyCLIP & MVTec AD & 135 & 120 & 42.75 & 43.26 & 33.83 & +9.62 [9.01, 10.23]\\
\addlinespace[1pt]
AdaCLIP & MVTec AD & 45 & 30 & 20.56 & 21.33 & 12.88 & +6.14 [5.71, 6.57]\\
AdaCLIP & MVTec AD & 75 & 60 & 33.68 & 34.97 & 21.10 & +16.89 [16.19, 17.60]\\
AdaCLIP & MVTec AD & 105 & 90 & 39.45 & 40.06 & 27.15 & +15.97 [15.38, 16.55]\\
AdaCLIP & MVTec AD & 135 & 120 & 41.91 & 42.41 & 33.22 & +12.88 [12.31, 13.45]\\
\addlinespace[1pt]
AnomalyVFM & MVTec AD & 45 & 30 & 18.17 & 18.86 & 11.39 & +5.55 [5.09, 6.01]\\
AnomalyVFM & MVTec AD & 75 & 60 & 27.52 & 28.57 & 17.24 & +8.17 [7.40, 8.94]\\
AnomalyVFM & MVTec AD & 105 & 90 & 32.83 & 33.51 & 21.23 & +8.09 [7.45, 8.74]\\
AnomalyVFM & MVTec AD & 135 & 120 & 34.84 & 35.58 & 24.84 & +6.02 [5.36, 6.68]\\
\addlinespace[1pt]
\bottomrule
\end{tabular*}
\end{table*}

\begin{table*}[t]
\centering\small
\caption{Every product's AnomalyDINO recall (\%) with 105 calibration images and one thousand paired draws. Left: MVTec AD. Right: VisA. Bold marks the highest value in each row.}
\label{tab:product-recall-mvtec}\label{tab:product-recall-visa}
\begin{minipage}[t]{.48\textwidth}\centering
\begin{tabular*}{\columnwidth}{@{\extracolsep{\fill}}lrrr@{}}
\toprule
Product & Uniform & Rank plan & \method\\
\midrule
Bottle & 19.58 & 0.00 & \textbf{70.73}\\
Cable & 16.59 & \textbf{75.40} & 71.86\\
Capsule & 14.33 & 0.00 & \textbf{47.57}\\
Carpet & 19.93 & 0.00 & \textbf{98.33}\\
Grid & 19.58 & 0.00 & \textbf{97.03}\\
Hazelnut & 19.57 & \textbf{97.07} & 91.89\\
Leather & 19.93 & \textbf{100.00} & 99.04\\
Metal Nut & 19.93 & 0.00 & \textbf{77.19}\\
Pill & 16.17 & 0.00 & \textbf{47.30}\\
Screw & 13.84 & \textbf{49.80} & 5.65\\
Tile & 19.93 & 0.00 & \textbf{88.20}\\
Toothbrush & 19.93 & 0.00 & \textbf{93.55}\\
Transistor & 15.10 & \textbf{50.39} & 33.25\\
Wood & 19.48 & 0.00 & \textbf{98.37}\\
Zipper & 19.15 & 0.00 & \textbf{52.47}\\
\midrule
Weighted mean & 17.72 & 34.85 & \textbf{66.01}\\
\bottomrule
\end{tabular*}
\end{minipage}\hfill\begin{minipage}[t]{.48\textwidth}\centering
\begin{tabular*}{\columnwidth}{@{\extracolsep{\fill}}lrrr@{}}
\toprule
Product & Uniform & Rank plan & \method\\
\midrule
Candle & 13.59 & 0.00 & \textbf{49.38}\\
Capsules & 23.85 & 0.00 & \textbf{25.73}\\
Cashew & 18.82 & 0.00 & \textbf{32.24}\\
Chewinggum & 23.45 & 0.00 & \textbf{86.71}\\
Fryum & 22.47 & 0.00 & \textbf{40.59}\\
Macaroni 1 & 12.07 & \textbf{34.19} & 1.08\\
Macaroni 2 & 4.60 & \textbf{6.87} & 0.86\\
PCB 1 & 17.23 & \textbf{56.18} & 20.64\\
PCB 2 & 14.47 & \textbf{48.40} & 6.43\\
PCB 3 & 15.45 & \textbf{54.99} & 10.71\\
PCB 4 & \textbf{13.94} & 0.00 & 11.35\\
Pipe Fryum & 14.06 & 0.00 & \textbf{78.88}\\
\midrule
Weighted mean & 15.06 & 20.95 & \textbf{24.23}\\
\bottomrule
\end{tabular*}
\end{minipage}
\end{table*}

\paragraph{Products and fitting images.}
Table~\ref{tab:product-recall-mvtec} gives every product's recall at $B=105$. A second AnomalyDINO fit uses the next four training-normal images of every product in the fixed ordering, with all test identities unchanged. Its encoder, preprocessing and score definition are unchanged. Table~\ref{tab:new-fitting-bank} compares the shared count rules with the strongest primary baseline over five hundred paired draws per budget. Fitting uses sixty images on MVTec AD and forty-eight on VisA, common to every rule and additional to $B$.
\begin{table}[t]
\centering\small
\caption{AnomalyDINO with a second set of four fitting images per product. Recall (\%), five hundred paired draws. Best primary is the strongest of the four primary baselines at each budget; B/M uses the same shared reference.}
\label{tab:new-fitting-bank}
\begin{tabular*}{\columnwidth}{@{\extracolsep{\fill}}lrrr@{}}
\toprule
Dataset / $B$ & Best primary & B/M & \method\\
\midrule
MVTec AD / 45 & 19.44 & 41.65 & 43.23\\
MVTec AD / 75 & 28.25 & 62.04 & 62.76\\
MVTec AD / 105 & 36.52 & 64.37 & 64.94\\
MVTec AD / 135 & 44.91 & 66.74 & 67.12\\
VisA / 45 & 18.84 & 21.41 & 22.22\\
VisA / 75 & 26.24 & 29.00 & 29.68\\
VisA / 105 & 19.44 & 30.30 & 30.71\\
VisA / 135 & 25.16 & 31.81 & 32.20\\
\bottomrule
\end{tabular*}
\end{table}

\paragraph{Product counts and production mixes.}
The product-count study uses 3,569 training normals after excluding the four fitting images per product. Five predetermined permutations define nested product sets with disjoint reference and future roles. The fifteen-product endpoint is measured once; all original defects measure recall. The twenty-one paired gains range from 6.53 to 20.85 points. Table~\ref{tab:workload-confirmation} varies shift size, alarm allowance, exceedance target and product proportions, with levels fixed before evaluating defects.
\begin{table*}[t]
\centering\small
\caption{All eighteen workload comparisons with Dinomaly and 105 calibration images. Recall (\%) over one thousand paired draws. Best is the strongest of the four primary baselines in that setting. Prop., Bal. and Conc. denote inventory-proportional, balanced and concentrated product counts.}
\label{tab:workload-confirmation}
\begin{tabular*}{\textwidth}{@{\extracolsep{\fill}}rrrlrrrr@{}}
\toprule
Slots & $q$ (\%) & $\delta$ (\%) & Mix & \multicolumn{2}{c}{MVTec AD} & \multicolumn{2}{c}{VisA}\\
 & & & & Best & \method & Best & \method\\
\midrule
50 & 5 & 5 & Prop. & 37.44 & 88.92 & 30.68 & 65.94\\
150 & 5 & 5 & Prop. & 59.06 & 92.14 & 42.38 & 69.57\\
200 & 5 & 5 & Prop. & 69.90 & 91.98 & 51.07 & 71.16\\
100 & 2 & 5 & Prop. & 22.60 & 51.19 & 20.09 & 36.87\\
100 & 10 & 5 & Prop. & 93.56 & 95.51 & 73.32 & 83.44\\
100 & 5 & 1 & Prop. & 35.47 & 78.75 & 30.16 & 56.71\\
100 & 5 & 10 & Prop. & 82.23 & 93.90 & 59.22 & 74.53\\
75 & 5 & 5 & Bal. & 32.16 & 53.40 & 30.80 & 68.27\\
75 & 5 & 5 & Conc. & 42.07 & 87.49 & 53.93 & 75.93\\
\bottomrule
\end{tabular*}
\end{table*}

\paragraph{Product-specific inspection requirements.}
Let $\mathcal H$ be a product set specified before calibration. Retain each product $c\in\mathcal H$'s separate reference size $n_c$ and decision level $\pi_c$. Their joint count law must satisfy $\Pr(\sum_{c\in\mathcal H}D_c>h)\leq\delta$, which is checked by convolution. A subset of any valid separate-reference plan meets this condition. Set
\begin{align*}
 N_0&=B-\sum_{c\in\mathcal H}n_c,\qquad
 m_0=\sum_{c\notin\mathcal H}m_c,\\
 F_0&=\sum_{c\notin\mathcal H}\frac{m_c}{m_0}F_c\qquad(m_0>0).
\end{align*}
For $m_0,N_0>0$, collect an independent reference of size $N_0$ from $F_0$. Let $D_0$ count its future normal alarms and $P_0$ be its conditional normal alarm probability averaged over the remaining workload. Sec.~S1 gives its Dirichlet law. Let $T_{m_0,d-1}$ be the largest independent binary-sum tail above $d-1$. Define the upper tails and their corresponding probability mass function:
\begin{align*}
 U_0(d)&=\mathbb E[T_{m_0,d-1}(P_0)],\quad 1\leq d\leq m_0,\\
 U_0(0)&=1,\qquad U_0(m_0+1)=0,\\
 b_0(d)&=U_0(d)-U_0(d+1).
\end{align*}
The lattice variable $Y_0$ with mass $b_0$ satisfies $\Pr(Y_0\geq d)=U_0(d)\geq\Pr(D_0\geq d)$. Independence across the retained products and the pool gives
\begin{equation*}
 \Pr\!\left(D_0+\sum_{c\in\mathcal H}D_c>h\right)
 \leq\Pr\!\left(Y_0+\sum_{c\in\mathcal H}D_c>h\right).
\end{equation*}
Each $D_c$ has the separate-reference count law from Sec.~S2. Convolving these laws with $b_0$ and searching the pool level enforces the original shift requirement. A zero pool level is feasible by the retained-count condition; it also applies when $N_0=0$. The retained products keep their scores, references, levels and randomizers, so every image receives its original decision. No products retained gives the shared design; all products retained gives the specified separate design without a pool.

We evaluate the count tails with 8,192-interval upper sums. For valid numerical upper tails $\widehat U_0$, replacing $\widehat U_0(d)$ by $\min_{j\leq d}\widehat U_0(j)$ preserves domination and makes their differences nonnegative. Convolution absorbs all counts above $h$ into one overflow state. The binomial/Markov comparison replaces $T$ by $C$ from Sec.~S4 in every pool tail and independently recalibrates its level under the same convolution.

The development examples retain screw's rank rule on MVTec AD and the macaroni rules on VisA. Table~\ref{tab:retained-rank} gives all budgets and the same-reference count comparison. At $B=105$, screw reaches 49.80\% and line-wide recall reaches 67.74\%. Mixed VisA rules give 34.19\% and 4.60\% on the two macaroni products, with 23.72\% line-wide recall.
\begin{table*}[t]
\centering\fontsize{9}{10.8}\selectfont
\caption{Keeping established product rules. Rank retains screw on MVTec AD and both macaroni products on VisA. Mixed retains the rank rule for macaroni1 and uniform rule for macaroni2. All budgets and variants use one thousand paired draws; the retained products were selected during development. Recall (\%), differences (points) and 95\% paired intervals.}
\label{tab:retained-rank}\label{tab:mixed-retained}
\begin{tabular*}{\textwidth}{@{\extracolsep{\fill}}llrrrrl@{}}
\toprule
Dataset & Rules & $B$ & All shared & Retained & B/M & Difference [95\% interval]\\
\midrule
MVTec AD & Rank & 45 & 44.96 & 32.60 & 31.37 & $-12.36$ [$ -12.66, -12.04 $]\\
MVTec AD & Rank & 75 & 64.18 & 54.20 & 52.07 & $-9.98$ [$ -10.32, -9.62 $]\\
MVTec AD & Rank & 105 & 66.01 & 67.74 & 67.30 & $+1.73$ [$ +1.35, +2.08 $]\\
MVTec AD & Rank & 135 & 66.50 & 68.43 & 68.06 & $+1.93$ [$ +1.39, +2.48 $]\\
VisA & Rank & 45 & 16.75 & 15.94 & 15.41 & $-0.81$ [$ -1.21, -0.40 $]\\
VisA & Rank & 75 & 22.79 & 22.24 & 21.43 & $-0.55$ [$ -0.99, -0.08 $]\\
VisA & Rank & 105 & 24.23 & 20.64 & 19.83 & $-3.60$ [$ -4.03, -3.18 $]\\
VisA & Rank & 135 & 25.62 & 24.70 & 24.17 & $-0.92$ [$ -1.26, -0.57 $]\\
VisA & Mixed & 45 & 16.75 & 14.30 & 13.84 & $-2.45$ [$ -2.86, -2.03 $]\\
VisA & Mixed & 75 & 22.79 & 19.71 & 18.99 & $-3.07$ [$ -3.50, -2.64 $]\\
VisA & Mixed & 105 & 24.23 & 23.72 & 23.37 & $-0.51$ [$ -0.98, -0.06 $]\\
VisA & Mixed & 135 & 25.62 & 25.50 & 24.97 & $-0.12$ [$ -0.44, +0.20 $]\\
\bottomrule
\end{tabular*}
\end{table*}

\paragraph{Uncertain production counts.}
Table~\ref{tab:uncertain-counts} fixes total shift size at one hundred and permits each product count to reach $\lfloor1.2m_c\rfloor$. Shared references retain their planned mixture; selected levels cover the declared count set. The reported recall uses nominal product weights over five hundred paired draws. Separate controls append normal alarm opportunities to reach every product's maximum count, keep the alarm threshold at five and reselect their levels by convolution. All rules use the same 105-image budget.
\begin{table*}[t]
\centering\small
\setlength{\tabcolsep}{4pt}
\caption{A fixed level for uncertain product counts. Each product count may increase by at most twenty percent, the total stays at one hundred, and all rules use 105 calibration images. Recall (\%) is measured at the nominal plan over five hundred paired draws. Planned uses the known-count shared level. All other columns use levels calibrated for the count set. B/M is the same-reference binomial/Markov comparison. The private controls use the componentwise maximum count vector and a fixed threshold of five alarms.}
\label{tab:uncertain-counts}
\begin{tabular*}{\textwidth}{@{\extracolsep{\fill}}llrrrrrr@{}}
\toprule
Dataset & Detector & Planned & Shared & B/M & Markov & Private uniform & Private rank\\
\midrule
MVTec AD & Dinomaly & 91.86 & 89.35 & 86.94 & 22.61 & 17.27 & 40.49\\
MVTec AD & AnomalyDINO & 65.56 & 63.57 & 61.65 & 16.00 & 15.61 & 30.60\\
VisA & Dinomaly & 70.58 & 67.18 & 63.93 & 16.36 & 18.49 & 34.38\\
VisA & AnomalyDINO & 23.82 & 21.66 & 19.59 & 4.82 & 12.56 & 17.47\\
\bottomrule
\end{tabular*}
\end{table*}

\paragraph{Further industrial datasets.}
We use all eight MVTec AD~2 products and all six MPDD products with DINOv2-B/14 features at resolution 448. AD~2 uses 50,000 randomly selected training-normal patch tokens and cosine distance. MPDD uses 443 training-normal images, a one-percent greedy coreset and Euclidean distance. AD~2 bilinearly upsamples the distance map to the image's original size before taking its maximum; MPDD takes the maximum of the $32\times32$ map. The same fitted features and memory serve every calibration rule.

AD~2 has 379 test-normal images and 705 defects; MPDD has 176 and 282. Their calibration budgets are 45 and 40. Offset and Relative reserve one independent normal image per product within that budget and use $s-a_c$ and $\log(s/a_c)$. All stored scores are positive. References, anchors and future images are disjoint. Every draw, including reference shortages, contributes to Table~\ref{tab:external-datasets}. The MPDD shared reference has 36 unavailable original-score draws and 22 anchored draws.
\begin{table*}[t]
\centering\small
\setlength{\tabcolsep}{4pt}
\caption{Additional all-product evaluations with frozen DINOv2 nearest-neighbor scores. Recall (\%) and observed shift exceedance (\%) over one thousand paired draws. Native uses the full calibration budget as a shared reference. Offset and Relative reserve one independent normal score $a_c$ per product within that budget, using $s-a_c$ and $\log(s/a_c)$. Pool takes the maximum of a $2\times2$ mean-window map. Fit affine and Fit quantiles align native scores using paid fitting images alone. Every pooled comparison uses identical scores and references within its row. Every draw is included.}
\label{tab:external-datasets}
\begin{tabular*}{\textwidth}{@{\extracolsep{\fill}}llrrrrrr@{}}
\toprule
Dataset & Score rule & $B$ & Shared & B/M & Markov & Tolerance & Exceedance\\
\midrule
MVTec AD 2 & Native & 45 & 8.99 & 8.66 & 1.82 & 3.78 & 4.90\\
MVTec AD 2 & Offset & 45 & 9.14 & 8.81 & 1.85 & 3.85 & 4.40\\
MVTec AD 2 & Relative & 45 & 8.34 & 8.04 & 1.69 & 3.51 & 4.20\\
MVTec AD 2 & Pool & 45 & 10.27 & 9.89 & 2.08 & 4.31 & 4.50\\
MVTec AD 2 & Fit affine & 45 & 9.65 & 9.29 & 1.96 & 4.05 & 4.10\\
MVTec AD 2 & Fit quantiles & 45 & 10.89 & 10.50 & 2.21 & 4.58 & 3.60\\
\multicolumn{8}{l}{Pool separate uniform: 6.56\%; rank: 3.09\%.}\\
\multicolumn{8}{l}{Separate uniform: 6.41\%; separate rank plan: 6.47\%.}\\
\midrule
MPDD & Native & 40 & 6.83 & 6.58 & 1.38 & 2.87 & 4.40\\
MPDD & Offset & 40 & 15.18 & 14.62 & 3.07 & 6.39 & 4.30\\
MPDD & Relative & 40 & 15.75 & 15.17 & 3.18 & 6.63 & 3.90\\
MPDD & Pool & 40 & 28.66 & 27.62 & 5.81 & 12.05 & 5.00\\
MPDD & Fit affine & 40 & 18.44 & 17.77 & 3.74 & 7.75 & 5.40\\
MPDD & Fit quantiles & 40 & 20.46 & 19.71 & 4.14 & 8.60 & 5.10\\
\multicolumn{8}{l}{Pool separate uniform: 10.97\%; rank: 21.96\%.}\\
\multicolumn{8}{l}{Separate uniform: 9.95\%; separate rank plan: 19.31\%.}\\
\bottomrule
\end{tabular*}
\end{table*}

\paragraph{Image-score structure.}
A fixed $2\times2$ mean window on the patch-distance map changes which local deviations dominate an image score. All calibration rules receive this new score with the same fitted normal images and memory. This score was selected on MPDD and AD~2 during development. Table~\ref{tab:external-datasets} also gives the complete comparison with the pooled image score. MPDD shared recall rises to 28.66\%, with a 21.83-point paired gain and interval $[21.47,22.18]$; its separate rank control reaches 21.96\%. Connector's recall changes from 5.27\% to 2.55\%. On AD~2, shared recall changes from 8.99\% to 10.27\% and separate rank from 6.47\% to 3.09\%. These results motivate improvements to image scoring alongside the collection design.

\paragraph{Aligning product scores with fitting images.}
Fitting images also align product score scales. Exclude each fitting image's patches from the memory bank when scoring it. Let $\Phi$ be the standard normal distribution function. Map each product's fitting-score quantiles at $\{.05,.10,.25,.50,.75,.90,.95\}$ to the corresponding values of $\Phi^{-1}$. Linearly join the knots and extend each tail with its adjacent interval's slope. Duplicate knots receive the average target; constant fitting scores keep the identity map. The map is strictly increasing and fixed before calibration. Table~\ref{tab:external-datasets} compares it with fitting-score mean/standard-deviation alignment. Both use the original 2,528 AD~2 and 443 MPDD fitting images, with zero additional normal images.

Quantile alignment raises shared recall from 8.99\% to 10.89\% on AD~2 and from 6.83\% to 20.46\% on MPDD. Paired gains are 1.91 points $[1.54,2.27]$ and 13.63 points $[13.28,13.98]$. MPDD exceeds its 19.31\% separate-rank control by 1.15 points $[0.76,1.54]$. Both separate rules keep every per-trial and per-product decision. Reference-reuse recall is 6.58\% and 12.35\%. These score choices were studied during development; intervals quantify resampling of the fixed images.

\end{document}